\documentclass{article}
\usepackage{microtype}
\usepackage{graphicx}
\usepackage{subcaption}
\usepackage{booktabs}
\usepackage{hyperref}
\usepackage[preprint]{icml2027}
\makeatletter
\renewcommand{\Notice@String}{\textit{Preprint.}}
\makeatother
\hypersetup{pdfauthor={Dushan N. Wadduwage}, pdfsubject={}}
\usepackage{amsmath}
\usepackage{amssymb}
\usepackage{mathtools}
\usepackage{amsthm}
\usepackage[capitalize,noabbrev]{cleveref}

\usepackage{array}
\usepackage{placeins}
\usepackage{enumitem}

\theoremstyle{plain}
\newtheorem{proposition}{Proposition}

\newcommand{\R}{\mathbb{R}}
\newcommand{\E}{\mathbb{E}}
\renewcommand{\Pr}{\mathbb{P}}

\icmltitlerunning{Placebos Pass as Active Treatments in Published Cell Screens}

\begin{document}

\twocolumn[
\icmltitle{Placebos Pass as Active Treatments in Published Cell Screens}
\begin{icmlauthorlist}
\icmlauthor{Dushan N. Wadduwage}{odu}
\end{icmlauthorlist}
\icmlaffiliation{odu}{School of Data Science, Department of Computer Science and Department of Physics, Old Dominion University, Norfolk, VA, USA}
\icmlcorrespondingauthor{Dushan N. Wadduwage}{dushan@cs.odu.edu}
\icmlkeywords{benchmarks, evaluation, confounding, permutation tests, negative controls, cell biology}
\vskip 0.3in
]
\printAffiliationsAndNotice{}

\begin{abstract}
Many cell screens apply each treatment, a compound or a gene change, to cells in wells on several plates and call it active if these wells resemble each other more than they resemble control wells.
Public screens often repeat a layout on all replicate plates, so these wells also share one position, and wells in one position resemble each other even without a treatment.
Such position effects have been known for two decades, but how many published calls they cause has hardly been measured, so we estimate how large this number can be, using \emph{placebos}: control wells that share one position, receive a made-up treatment name, and go through the published analysis.
Five of eight published analyses call 13 to 49\% of the placebos active, although their own $p$-value cut-offs allow at most 8\% (one uses a threshold and no test); more plates of one layout raise this share, and in four of the five nearly all of these calls disappear when the same wells are regrouped so that their positions differ.
Benchmarks of image models reward networks that recognise the well: in a cell classification task that at least nine vision papers use, a small network that we trained on one of the two wells of every class (the gene that a compound targets) names the class for 46\% of the new cells from this well, but for only 2\% of the cells from the other well (53 and 9\% if both wells hold the same compound).
Existing screens with several hundred placebos all over the plate can be repaired (we do so for one), at a cost in power, by requiring that a treatment scores higher than nearly all placebos, and new screens avoid the problem if every plate gets its own random layout and all wells are processed alike.
\end{abstract}

\section{Introduction}
\label{sec:intro}

Cell screens now treat cells with more than 100,000 compounds, switch thousands of genes on or off, and record the response in images, proteins, or gene expression \citep{subramanian2017l1000,chandrasekaran2025genes,dagher2025nelisa,chandrasekaran2026compounds}.
These screens run on plates, trays that usually hold 384 small wells.
Each treated well holds cells with one \emph{treatment}, a compound or a changed gene, and some wells of every plate, the \emph{control wells}, hold no treatment of interest.
To find out whether a treatment has an effect, such a screen repeats it on several \emph{replicate plates} and asks whether the wells with this treatment resemble each other more than they resemble the control wells.
If they do, the treatment is called \emph{active}.
Many benchmarks of image models ask the same question: the better model brings replicates closer together.

\begin{figure*}[t]
\centering
\includegraphics[width=\textwidth]{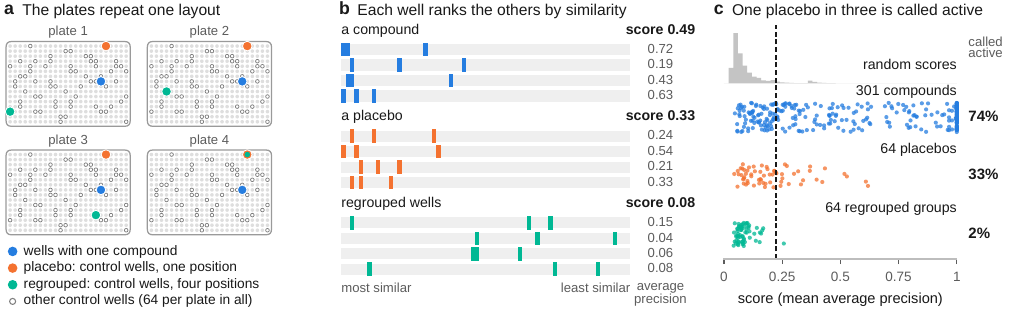}
\caption{\textbf{In a laboratory with four replicate plates, the published analysis calls one placebo in three active.}
(a)~The wells with one compound share a position on all four plates (19 of the 301 compounds fill two), and so do the wells of a placebo, control wells with a made-up treatment name. Regrouped wells are control wells from four positions; pale dots are other compounds.
(b)~Each well of a group ranks the three others (coloured) among the control wells of its own plate (grey), from the most to the least similar. Each group shown has the median score of its kind (compounds: of those with four wells; placebos: of those called active).
(c)~Scores of all groups. Groups of four wells to the right of the dashed line, the cut-off of the publication, are called active; 7.6\% of the random scores lie there. Data: JUMP reference plates of one laboratory (\cref{sec:audit}).}
\label{fig:example}
\end{figure*}

In many screens, however, the replicates also share their position on the plate: a robot copies whole plates, so every replicate plate has the same \emph{layout}, the plan of which treatment or control stands where (\cref{fig:example}a).
Wells in one position resemble each other even without a treatment, because evaporation, temperature, and handling vary across a plate \citep{lundholt2003edge,malo2006statistical}.
Replicates can therefore resemble each other because of the treatment, the position, or both, and the comparison cannot tell which.

Such position effects have been known for two decades \citep{malo2006statistical}, and the authors of the public screens name them as a confounder \citep{way2022morphology,chandrasekaran2024pilot,chandrasekaran2025genes}.
Even a simple check has been suggested and tried (\cref{sec:related}): whether control wells in one position resemble each other more than random pairs of control wells \citep{caicedo2017strategies}.
For the analyses that we audit, however, we found no count of the treatments called active only because of their position.

With \emph{placebos} we estimate how large this number can be.
In a clinical trial, a placebo looks like the drug but contains none of it.
On a plate, control wells can play this part: we take those in one position of all replicate plates, give them a made-up treatment name, and repeat the published analysis.
They have a position but no treatment, so an analysis that calls many placebos active responds to the position.
This needs no new experiment and gives four findings:
\begin{itemize}[leftmargin=*]
\item \textbf{Five of eight published analyses call 13 to 49\% of the placebos active.} Their own $p$-value cut-offs allow at most 8\% (one uses a threshold and no test). If we regroup the same control wells so that their positions differ, the share is only 0 to 16\%. Four use the software copairs \citep{kalinin2025map}, whose new version calls 34 to 81\% of the placebos active (\cref{sec:audit}).
\item \textbf{More plates of one layout produce more false calls.} With 2, 3, 4, and 16 reference plates of the JUMP consortium, 15, 17, 11, and 41\% of the placebos have $p\le0.05$, because every plate repeats the position (\cref{fig:audit}c).
\item \textbf{Benchmarks reward image models that recognise the well.} In a cell classification task that at least nine vision papers use, a small network that we trained on one of the two wells of every class (the gene that a compound targets) names the class for 46\% of the new cells from this well but 2\% of those from the other, which mostly holds another compound. With seven image models, different compounds in one position earn 29 to 45\% of the score of real compounds; our score compares only wells in one position and keeps most model differences (\cref{sec:benchmarks}).
\item \textbf{Placebos remove false calls, and varied positions prevent them.} If a treatment must score higher than nearly all placebos, 20 instead of 57\% stay active in a screen of overexpressed (switched-on) genes, but weak effects are missed. In simulations, new screens with a random layout on every plate miss fewer (\cref{sec:repair}).
\end{itemize}

\section{Related Work}
\label{sec:related}

\textbf{Position effects are well known in cell screens.}
Reviews of screening describe edge effects and gradients and advise randomising positions \citep{malo2006statistical,caicedo2017strategies}, which \citet{way2022morphology} call infeasible with their equipment.
Several studies state that shared positions make replicates look more similar \citep{cimini2023optimizing,yan2025cpdistiller,treis2026pairedview}, and some compare replicates with and without a shared position.
The test of the Python package copairs (\cref{sec:problem}) calls 88\% of the CRISPR guides (gene knockouts) of one data set active when their replicates share a position and 55\% when they do not \citep{kalinin2025map}; on the JUMP reference plates, the recall of replicates by one set of features falls from 25 to 5\% without the wells in the position of the query \citep{hayir2026morphohelm}, but most replicates left come from one other laboratory.
A shared position may add similarity, or a new one may hide a real effect. Control wells can tell, as they have no effect to hide.

\textbf{Control wells have hardly been used for this purpose.}
In a public notebook of the JUMP pilot, 27 to 42\% of 64 control positions exceed the similarity of 95\% of random groups \citep{jump2024notebooks}.
\citet{rohban2017systematic} used 26 pairs of control wells that share a position away from the edge as a null distribution for a small set of overexpressed genes and, after correcting for rows and columns, saw no surplus of small $p$-values; with another test and no such steps we see one (\cref{app:further}).
\citet{way2022morphology} took the null distribution of their test from wells in the same position of other layouts; the later tests with copairs use no such reference.
In the study closest to ours, 99\% of the knockouts of genes that the cells do not express look active to a new network; the authors blame the shared position and leave the genetic data out \citep{wu2026phenocompass}.
Others correct for the position \citep{chandrasekaran2025genes,yan2025cpdistiller} or avoid fixed layouts \citep{kraus2025rxrx3core}.
None of these studies counts the published calls due to the position.

\textbf{Permutation tests need exchangeable units.}
A permutation test keeps its error rate (is \emph{exact}) if the permuted units are \emph{exchangeable}: swapping them would not change the distribution of the data \citep{fisher1935design,winkler2015multilevel}.
Dependent units that count as independent are pseudoreplicates \citep{hurlbert1984pseudoreplication}.
The manual of copairs warns that the null distribution of its new version can be ``too narrow when replicates share structure the references lack, such as a well [\dots]'' and advises matching the references or testing whole units \citep{copairs2026guide}; we measure how often this happens in published data.
\citet{wadduwage2026beyond} permute the labels of whole patients or isolates and not of single images.
Our placebos are an empirical null \citep{efron2004choice} and negative controls \citep{lipsitch2010negative}.

\textbf{Benchmarks often reward shortcuts.}
Classifiers learn shortcuts \citep{geirhos2020shortcut}.
They recognise the hospital of a radiograph \citep{zech2018variable}, the block of time in which all brain recordings of a class were made \citep{li2021perils}, or the background of photos of plant diseases \citep{noyan2022uncovering}.
Benchmarks also suffer from wrong test labels \citep{northcutt2021labelerrors}, leakage between splits \citep{kapoor2023leakage}, metrics that reward the average shift of treated cells \citep{vinastorne2026systema}, and tasks that untrained networks solve as well as trained ones \citep{svatko2026bioimaging}.
Few papers guard against the shortcut that we study, the position: of 35 arXiv papers since 2024 that compare models or representations on an audited data set, six name the position or the layout as a confounder, and two leave out pairs that share a position (\cref{app:literature}).

\section{Problem Formulation}
\label{sec:problem}

\subsection{A Profile Mixes Treatment and Position Effects}
\label{sec:model}
Many public screens use \emph{fixed layouts}: each layout is repeated on $n$ replicate plates, so all replicates of a treatment share one position.
Every well is described by a vector of features, its \emph{profile}, for example the average size and brightness of its cells or the output of a neural network.
The profiles are then processed, for example by scaling each plate and correcting for differences between \emph{batches}, plates that were handled together.
We model the processed profile $x_{iw}\in\R^d$ of the well in position $w$ on plate $i$ as a sum,
\begin{equation}
x_{iw} = \underbrace{\gamma_w}_{\text{position}} + \underbrace{\tau_{t(w)}}_{\text{treatment}} + \underbrace{\varepsilon_{iw}}_{\text{noise}},
\label{eq:model}
\end{equation}
where $t(w)$ is the treatment in position $w$.
Control wells have $\tau=0$, the position effect may differ between layouts and batches, and the noise is independent with mean zero.
A screen tests the null hypothesis $\tau_t=0$ (no effect).

\subsection{A Treatment Scores High If Its Wells Are Similar}
\label{sec:score}
Most of the screens in this paper run this test with the Python package copairs \citep{kalinin2025map}, which treats every well as a search query.
Take a compound in a laboratory with $n=4$ replicate plates and $M=64$ control wells on each (\cref{fig:example}).
Each of its four wells ranks 67 other wells by the cosine similarity of their profiles to its own: the three other wells with the compound and the 64 control wells of its own plate.
Let $r_{i1}<\dots<r_{i,n-1}$ be the ranks of the other wells with the compound in the list of its well on plate $i$.
Its average precision and the score of the compound, the \emph{mean average precision} (mAP), are
\begin{equation}
\mathrm{AP}_i=\frac{1}{n-1}\sum_{k=1}^{n-1}\frac{k}{r_{ik}}
\quad\text{and}\quad
S(t)=\frac1n\sum_{i=1}^{n}\mathrm{AP}_i.
\label{eq:map}
\end{equation}
In the first list of \cref{fig:example}b the ranks are 1, 2, and 20, so $\mathrm{AP}_1=(\frac11+\frac22+\frac3{20})/3=0.72$.
It is 1 if the three wells come first and falls with every control well before them.

\subsection{The \texorpdfstring{$p$}{p}-Value Ignores the Shared Position}
\label{sec:chance}
A score is high if random scores rarely reach it.
The test draws random scores $S^*_1,\dots,S^*_B$ and computes the $p$-value
\begin{equation}
p(t)=\frac{1+\#\{b:S^*_b\ge S(t)\}}{1+B}.
\label{eq:p}
\end{equation}
The compound is \emph{called active} if $p(t)$ is at most the \emph{cut-off} $\alpha$.
The publications set $\alpha$ to limit the false discovery rate, the share of false calls among all calls, to 5 or 10\% \citep{benjamini1995controlling}; $\alpha$ then lies near 5 or 10\% of the share called active.
This needs \emph{valid} $p$-values: at most a share $\alpha$ of the compounds without an effect has $p\le\alpha$.

Two versions of copairs draw the random scores in different ways.
All audited analyses with copairs ran the old version (up to 0.5.5), one of them in an earlier form (\cref{app:data}); we call the test that a publication ran the \emph{published test}.
The old version permutes ranks: it puts the $n-1$ other wells of the compound at random places in one list of $M+n-1$ wells (one list per $M$ if $M$ varies), as if they had nothing in common, and takes its average precision (it counts only $S^*_b>S(t)$ in \cref{eq:p}).
With four or more plates and one $M$ this test is stricter than necessary (conservative) at cut-offs up to 0.1, because the single list varies more than the mean of $n$ lists.
The new version (0.6 and later, November 2026) permutes labels: on every plate it gives the name of the compound to one well, drawn at random from the well with the compound and the $M$ control wells, and computes the score in \cref{eq:map} from the measured similarities.

Neither version accounts for the position.
In \cref{fig:example} the compound stands in well H19 on all four plates, while the new version draws a new well on every plate, such as N01, J04, M18, and A20, the regrouped wells of the figure.
These wells share no position and score low, but the wells in H19 could resemble each other even if the compound did nothing.
On a fixed layout, a test has to move the name to one new position on all plates, as we do with placebos (\cref{sec:calibrated}).

\Cref{eq:model} shows how the position enters the score: for two replicates in position $w$ on plates $i\ne j$ of one batch, the inner product, the numerator of the cosine, is on average
\begin{equation}
\E\,\langle x_{iw},x_{jw}\rangle=\|\gamma_w+\tau_t\|^2,
\label{eq:similar}
\end{equation}
whereas a replicate and a control well in position $v$ have $\langle\gamma_w+\tau_t,\gamma_v\rangle$, which averages to about zero over $v$ in most screens, as processing centres each plate.
Treatment or position can raise the score, so the test misses its question:
\begin{equation}
\underbrace{\tau_t=0\,?}_{\text{what the screen asks}}
\qquad\qquad
\underbrace{\gamma_w+\tau_t=0\,?}_{\text{what the test answers}}
\label{eq:mismatch}
\end{equation}

More plates only repeat the position: with permuted labels, the $p$-value of the mean similarity tends to zero as $n$ grows for nearly every placebo (\cref{prop:replicates}).
The data hold $\gamma_w$ and $\tau_t$ only as a sum, so every test needs an assumption about the position (\cref{prop:alias}).

\section{Method}
\label{sec:method}

\subsection{Placebos Estimate the Calls Due to the Position}
\label{sec:placebos}
\begin{table}[t]
\caption{\textbf{Placebos and regrouped wells hold no treatment of interest, so calling them active is a false call.} Each row describes the wells of one group, which stand on different plates.}
\label{tab:groups}
\centering
\small
\setlength{\tabcolsep}{4.4pt}
\begin{tabular}{@{}lllll@{}}
\toprule
group & wells & treatment & position & layout \\
\midrule
treatment & treated & same & same & same \\
placebo & control & none & same & same \\
regrouped wells & control & none & different & same \\
mixture & treated & different & same & different \\
shuffled names & treated & different & different & same \\
\bottomrule
\end{tabular}
\end{table}
Control wells show the effect of the position alone, because they hold no treatment of interest.
A \emph{placebo} is a group of control wells that receives a made-up treatment name and is arranged like the wells of a treatment: on a fixed layout, in one position on all replicate plates (\cref{tab:groups}).
The other control wells keep their role, and the analysis runs as published (\cref{app:data}).
Every placebo called active is a false call, and we assume the same error for treatments without an effect.
From the $p$-values $p_1,\dots,p_J$ of $J$ placebos we estimate the \emph{false positive rate}, the share of groups without an effect called active, by
\begin{equation}
f=\frac{\#\{j:p_j\le\alpha\}}{J}.
\label{eq:f}
\end{equation}
Valid $p$-values keep $f$ at about $\alpha$ or below.
To check that the position causes these calls, we regroup the same control wells so that each group holds different positions.

In \cref{fig:example}, $\alpha=0.076$ (10\% of the 76\% called active on all reference plates), so on average at most 5 of the $J=64$ placebos should be called active.
The published test calls 21 active ($f=33\%$), but 1 of 64 regrouped groups.

Many screens keep their control wells in a few columns, where placebos say little about the rest.
There we use a layout of control wells (\cref{sec:audit}) or \emph{mixtures}, wells with different treatments from one position of different layouts.
Mixtures reach every position but miss what is particular to a layout or a batch.
\emph{Shuffled names}, exchanged at random within every plate, show what all treated wells share.

\subsection{Placebos Bound the Share of False Calls}
\label{sec:remaining}
Let $c$ be the share of treatments called active and $\pi$ the share with an effect.
The test calls at most all of these active and, if the others are called as often as placebos, a share $f$ of the others, so $c\le\pi+(1-\pi)f$ and
\begin{equation}
\pi\ge\frac{c-f}{1-f}.
\label{eq:remaining}
\end{equation}
The right side is the \emph{minimum share} $\rho$ \citep{abbott1925method}; up to $1-\rho/c$ of the calls may be false.

\subsection{The Calibrated Test Compares with Placebos}
\label{sec:calibrated}
A screen with many placebos can be repaired as it is: our \emph{calibrated test} replaces the random scores in \cref{eq:p} by the scores $S_1,\dots,S_J$ of placebos with as many wells,
\begin{equation}
p_{\mathrm{cal}}(t)=\frac{1+\#\{j:S_j\ge S(t)\}}{1+J}.
\label{eq:calibrated}
\end{equation}
It works with any score, and it is valid if treatments without an effect score like placebos (\cref{prop:valid}).
Where control wells cover few positions, we use mixtures (\cref{sec:repair}).

If every batch holds several layouts, a treatment can also be compared with the wells in its position of the other layouts, the reference of \citet{way2022morphology}.
We use this comparison to repair a score (\cref{sec:benchmarks}) and a test (\cref{sec:repair}).

\section{Results}
\label{sec:results}

\subsection{Five Analyses Call 13 to 49\% of the Placebos Active}
\label{sec:audit}

\begin{table*}[t]
\caption{\textbf{Five of the eight analyses call 13 to 49\% of the placebos active.} Brackets: 95\% intervals (units: \cref{app:data}). Treatments count once per laboratory or condition (L1000: per signature, \cref{app:data}). All are measured in images except the proteins (on plates of the pilot) and L1000 (RNA). Plates: number with the same layout. $J$: number of placebos. Allowed: the highest average share that the cut-off $\alpha$ of the publication allows. Last two columns: $\rho$ and $1-\rho/c$ of \cref{sec:remaining}, with $f$ from the placebos, from $^{*}$the layout of control wells (44\%, see text), or from $^{\dagger}$shuffled names (0.6\%). $^{\ddagger}$47 (33--58) and 38 if every laboratory is bounded on its own.}
\label{tab:analyses}
\centering
\small
\setlength{\tabcolsep}{3.65pt}
\begin{tabular}{@{}lrrrrrrlll@{}}
\toprule
 & & & \multicolumn{2}{c}{treatments (\%)} & \multicolumn{3}{c}{placebos (\%)} & with an effect, & calls false, \\\cmidrule(lr){4-5}\cmidrule(lr){6-8}
analysis & treatments & plates & published & our run & $J$ & allowed & our run & at least (\%) & up to (\%) \\
\midrule
JUMP pilot & 2,444 & 4 & 71 & 71 & 496 & 2--5 & 33 (27--38) & 56 (51--61) & 20 (15--27) \\
JUMP reference plates & 2,106 & 4--25 & 77 & 76 & 453 & 8 & 49 (31--68) & 54 (46--60)$^{\ddagger}$ & 30 (19--44)$^{\ddagger}$ \\
JUMP overexpressed genes & 13,739 & 5 & 57 & 57 & 657 & 6 & 36 (31--41) & 33 (29--38) & 42 (35--49) \\
JUMP knocked-out genes & 7,971 & 5 or 7 & 70 & 70 & 514 & 7 & 1.2 (0.3--2.2) & 47 (39--53)$^{*}$ & 33 (27--42)$^{*}$ \\
JUMP main compounds & 112,462 & varied & 15 & 15 & -- & 2 & -- & 15$^{\dagger}$ & 3$^{\dagger}$ \\
Secreted proteins & 300 & 4 & 39 & 39 & 64 & 2 & 13 (5--20) & 30 (20--39) & 22 (8--44) \\
LINCS compounds & 1,558 & 2--5 & 34 & 34 & 672 & 2 & 0.1 (0.0--0.4) & 33 (30--37) & 0.3 (0.0--0.9) \\
L1000 compounds & 268,426 & 3 & -- & 47 & 14,391 & -- & 34 (31--37) & 19 (16--22) & 60 (55--65) \\
\bottomrule
\end{tabular}

\end{table*}

\begin{figure*}[t]
\centering
\includegraphics[width=\textwidth]{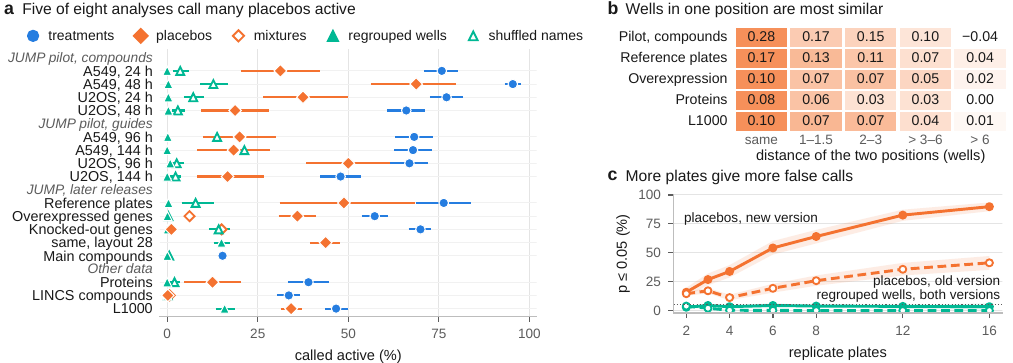}
\caption{\textbf{Five of eight published analyses call many placebos active, because wells in one position resemble each other.}
(a)~Share of groups called active by the published test (L1000: a threshold). Groups in orange share a position, groups in green do not; hollow marks are treated wells. A549, U2OS: cell lines; h: hours. ``Same, layout 28'': the layout of this screen with only control wells.
(b)~Mean similarity (cosine; L1000: rank correlation) of two control wells on different replicate plates, by their distance.
(c)~Share of placebos and of regrouped wells with $p\le0.05$ on the reference plates of three laboratories (dotted: 5\%). Bars and bands: 95\% intervals.}
\label{fig:audit}
\end{figure*}

\textbf{Our shares of active treatments match the published ones within one point.}
We audited eight analyses of public screens whose authors release code or results for every treatment (\cref{tab:analyses}); a ninth uses plates of the pilot again and is not counted (\cref{app:data}).
Five of the eight belong to JUMP, a consortium that images cells after it adds a compound or changes a gene: the pilot \citep{chandrasekaran2024pilot}, the overexpressed genes (each added by a piece of DNA, the construct) and the knocked-out genes \citep{chandrasekaran2025genes}, the main set of compounds, and the reference plates that accompany it, from seven laboratories \citep{chandrasekaran2026compounds}.
Two come from the publication that introduced copairs \citep{kalinin2025map}: images of cells treated with compounds of the LINCS project, and amounts of secreted proteins.
The last one is L1000, the gene expression profiles of the Connectivity Map \citep{subramanian2017l1000}.

Where the authors publish the scores of single treatments, over 99.9\% of ours agree to four decimals.
The cut-off $\alpha$ of each publication then also decides about the placebos.
It lies between 0.015 and 0.076, so on average at most 2 to 8\% of them should be called active.
L1000 publishes no test; here ``active'' means that the 75th percentile of the correlations between replicates is at least 0.2, one of two conditions that its documentation sets for a reproducible signature \citep{clue2026glossary}; with both, 22\% of the placebos pass (\cref{app:data}).
We planned most analyses before we ran them (exceptions: \cref{app:plan}).
\Cref{sec:audit,sec:benchmarks} use no simulated data (full list: \cref{app:data}).

\textbf{False calls drop to 0 to 16\% when positions differ.}
Among overexpressed genes, the published test calls 57\% of the constructs active, but also 36\% of the placebos, six times the 6\% that its cut-off allows (\cref{tab:analyses,fig:audit}a), although the authors subtract the mean of every position over all layouts.
In the four other analyses the share of placebos called active is 13 to 49\% (\cref{tab:analyses}); it varies from 17 to 69\% among the conditions of the pilot and from 19 to 93\% among the laboratories of the reference plates.
If the positions differ, the share falls below 1\% in four of the five analyses and to 16\% in L1000 (from 32\%; \cref{app:data}).

\textbf{Up to 42\% of the calls among overexpressed genes may be false.}
Suppose that 33 of 100 constructs have an effect and the published test finds them all. If it calls 36\% of the other 67 active, like the placebos, it reaches its 57 calls: $33+24=57$.
With fewer effects it could not reach 57, so at least 33\% (95\% interval 29--38) of the constructs have an effect if the others are called as often as placebos (\cref{eq:remaining}), and up to 42\% (35--49) of the calls (24 of 57) may be false.
In the other four, this limit is 20 to 60\% (\cref{tab:analyses}).

Mixtures, our planned reference, are called active in only 6\% (5--7) of the cases.
But they combine batches, and in this screen every batch has its own position effects: on four plates with equally many control wells, 19\% (14--25) of the groups of four constructs from one position and batch are called active, but 1\% if they come from four batches (\cref{app:data}).
Our reference is therefore the placebos (28\% on four plates), which also share their layout, as replicates do; with groups from one batch, up to 23 instead of 38\% of the calls on four plates may be false.

\textbf{The knocked-out genes may hide the same problem.}
In 25 of their 28 layouts, nearly all control wells stand in two columns near the edge.
Nearly all placebos come from there and resemble the other control wells, so only 1\% are called active, whereas treated wells differ from these columns whatever they target: the new version of copairs calls 21\% of the placebos but 83\% of the shuffled names active.
In two other layouts, with control wells all over the plate, 17\% of the placebos are called active, but 1\% after regrouping.
Layout 28 holds only control wells.
Labelled like the usual layouts, 44\% (40--48) of the groups in positions of treated wells are called active, but 15\% if only their positions differ (22 and 3\% with equally many control wells; \cref{app:data}).

\textbf{Two analyses have a false positive rate below 1\%.}
In the main set of compounds, most compounds change their position between plates.
Placebos therefore do not apply, but if wells in one position exchange their names between plates, so that a group keeps its positions but not its compound, only 0.7\% are called active.
The spread over laboratories protects this set as well: grouped by position, 1 to 17\% of its control wells are called active on four plates of one laboratory (median of nine: 5\%), but 1.5\% on the plates of the compounds (cut-off: 1.5\%).
In LINCS, the published test calls 0.1\% of the placebos and 0.7\% of the mixtures active (7.0\% of the placebos before whitening).

\textbf{About half of the position effect or more extends to neighbouring wells.}
Two control wells on different plates are most similar if they share a position, and their similarity falls with the distance between their positions (\cref{fig:audit}b).
In the five analyses with many false calls, direct neighbours keep 47 to 73\% of the similarity that a shared position adds over distant wells (\cref{tab:distance}), so about half of the effect or more belongs to a region of the plate.
The edge explains only part of the false calls: without the two outer rings and with a new cut-off, 15 instead of 36\% of the placebos are called active among overexpressed genes (29\% with as few control wells on whole plates), 19 instead of 33\% in the pilot, and 37 instead of 49\% on the reference plates (\cref{app:edge}).
Cell numbers, which the authors regress out, and the content of the control wells explain few of these calls among overexpressed genes (\cref{app:cause,app:data}).

\textbf{More plates of one layout produce more false calls.}
Every further plate of a fixed layout repeats the position.
On the reference plates, 15, 17, and 11\% of the placebos have $p\le0.05$ with 2, 3, and 4 plates and 41\% with 16, but at most 4\% of the regrouped wells (\cref{fig:audit}c, \cref{app:replicates}).
With the new version of copairs the share rises from 16\% with 2 plates to 34\% with 4 and 90\% with 16.
At the published false discovery rates, this version calls 34 to 81\% of the placebos active in the four of the five analyses that use copairs (\cref{app:newversion}).
The two analyses with few false calls depend on the old version: the new one calls 23\% of the LINCS placebos active and 17\% of the shuffled names in the main set, whose control wells keep their columns.

\textbf{Other tests and corrections leave false calls.}
At $p\le0.05$, an energy and a classifier test \citep{szekely2013energy,lopezpaz2017classifier} call 77 to 80\% of the overexpression placebos active, but 1 to 2\% of the regrouped wells; \emph{percent replicating}, a threshold for the similarity that ignores the position, passes 82\% (\cref{app:tests}).
Corrections for the position leave false calls in most screens.
Subtracting row and column medians \citep{malo2006statistical} lowers the share of placebos called active from 13 to 0\% among proteins, but only from 36 to 11\% among overexpressed genes and from 49 to 36\% on the reference plates (\cref{app:corrections}, also for knocked-out genes and position means).

\subsection{Benchmarks Reward Models That Recognise Wells}
\label{sec:benchmarks}

\begin{figure*}[t]
\centering
\includegraphics[width=\textwidth]{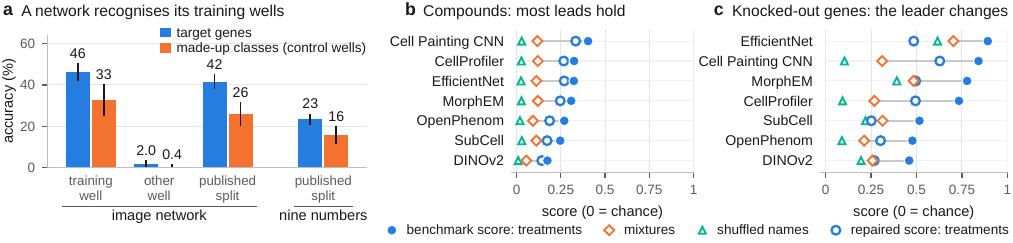}
\caption{\textbf{Benchmarks reward image models that recognise the well or its position.}
(a)~Accuracy for 160 target genes and 32 made-up classes of two control wells (chance 0.5\%). Training and other well: the network trains on one well of every class and is tested on new cells of this well and the other. Published split: cells are divided at random. Nine numbers: a classifier of the channel intensities and the cell area, which already recognises wells. Means of three seeds; 95\% intervals from resampling classes, averaged over the seeds (\cref{tab:cells}).
(b,~c)~Scores of seven models in JUMP-lite; the scales of the two kinds of score differ.}
\label{fig:models}
\end{figure*}

\textbf{Accuracy falls from 46 to 2\% in a new well.}
In the single-cell task known as JUMP-CP, a network sees the image of one cell and names the target gene of the compound in its well, one of 160, or the control.
\citet{bao2023contextvit} and \citet{bao2024channelvit} introduced this task, and at least seven more papers compare vision transformers on it (\cref{app:cells}).
In its usual form, all cells come from \emph{one} plate of the JUMP pilot, on which every target fills two wells.
The published split divides the cells at random, so every test cell comes from a well that also gave training cells, and a network can find its class by its well; \citet{moshkov2024learning} call the result of such a split overly optimistic.

To measure this leak, we divided the 64 control wells at random into 32 made-up classes of two wells and trained a small residual network on one well of each of the 192 classes (\cref{fig:models}a).
It names the right target for 46\% of the new cells from this well, but for only 2.0\% of the cells from the other well of the same target (chance 0.5\%).
Most targets have a different compound in each well, but for the 14 with one compound the share still falls from 53 to 9\%.

The network even learns to tell control wells apart.
With the published split, it assigns 42\% of the cells of the targets to the right class, but also 26\% of the cells of the made-up classes.
From the frozen features of a published network \citep{bao2024channelvit}, a linear classifier finds the right one of 64 control wells for 63\% of the new cells (chance 1.6\%), although the network learned to give all of them one label (\cref{app:cells}).
The task cannot tell how much of the best accuracies in the nine papers, 58 to 95\%, comes from wells.

\textbf{Among compounds, mixtures earn up to 45\% of the score.}
Other benchmarks rank image models by the score of \cref{eq:map}.
JUMP-lite \citep{munoz2026jumplite} averages it over all treatments, rescaled so that chance is 0 and perfect retrieval is 1 (the \emph{benchmark score}), for four of its eleven tasks; we use the two whose layouts have a plate in each of five batches.
We follow its authors' processing and reproduce its scores within 0.007 (CellProfiler: 0.041; \cref{app:ranking}).
Most of its control wells fill two columns, so we use mixtures, which come from the same five batches as the replicates.
Over seven models, they earn 29 to 45\% of the score of real compounds (\cref{fig:models}b).
Shuffled names, here also from different layouts, earn 5 to 12\%, so the position adds 22 to 33\%, depending on the model.
On knocked-out genes, mixtures earn 36 to 79\% (\cref{fig:models}c), shuffled names already 12 to 69\%, because all treated wells differ from the control wells (\cref{sec:audit}); the position adds 10 to 26\%.

We repair the score by a comparison with other layouts (\cref{sec:calibrated}).
Take two replicates A and B: among the wells \emph{in the same position} of layouts that were handled shortly before or after that of B, we count those that are less similar to A than B is, and rescale the count (0: chance, 1: perfect).
Without treatment effects, this \emph{repaired score} (\cref{eq:repaired}) is 0 on average if a position acts alike in all layouts and their order is random (\cref{app:ranking}); here the order was fixed, and placebos keep 0.01 to 0.08 if every plate is scaled on its control wells (otherwise up to 0.27).
Among compounds the repaired score confirms 17 of 19 clear differences between models (95\% interval without zero; 11 if the score of the placebos is subtracted) and leaves the others open; the exact test of \cref{prop:valid}b, which has less power, confirms none (\cref{app:ranking}).
Among knocked-out genes the repaired score confirms 14 of 20, leaves 4 open, and reverses 2, and the lead passes between two networks that we added (\cref{app:ranking}): EfficientNet \citep{tan2019efficientnet}, trained on photographs, leads the benchmark score (0.89 against 0.84) but earns 0.62 already with shuffled names, and the Cell Painting CNN \citep{moshkov2024learning} leads the repaired score (0.63, EfficientNet 0.48).

\subsection{Placebos Remove False Calls at a Cost in Power}
\label{sec:repair}

\textbf{Only 20\% of the overexpressed constructs stay active.}
We applied the calibrated test (\cref{eq:calibrated}, false discovery rate 10\%) to the two JUMP gene screens, with 657 placebos for the overexpressed constructs and 63,571 mixtures for the knocked-out genes.
Of the treatments with five replicate wells, 20\% (16--26) of 13,658 constructs and 56\% (52--60) of 6,422 knockouts stay active, instead of 57 and 70\%.
The second share is too high, because mixtures combine layouts: 22\% of the groups of layout 28 pass as well, and against these, depending on their content, 0 to 40\% of the knockouts stay active (\cref{app:neighbours}).
Among the constructs, treated wells support the test: of the groups from one batch in \cref{sec:audit}, 19\% pass the published test but only 0.4\% (0.2--0.6) the calibrated test on four plates (\cref{app:data}).

Independent evidence supports the calls that stay more than those that drop out (\cref{fig:genes}).
Of the constructs, 3,223 have a second construct for the same gene in another position of another layout.
It \emph{confirms} the first if, among the constructs of its own layout, it is one of the 5\% most similar to the first; by chance, 5\% would be.
This holds for 56\% (50--62) of the constructs that stay active, for 20\% (17--23) of those that drop out, and for 10\% (8--12) of those that neither test calls active.
The calls that drop out thus contain some real effects; under two assumptions (\cref{app:neighbours}), 35\% (30--40) of all constructs have one.

\begin{figure}[t]
\centering
\includegraphics[width=\columnwidth]{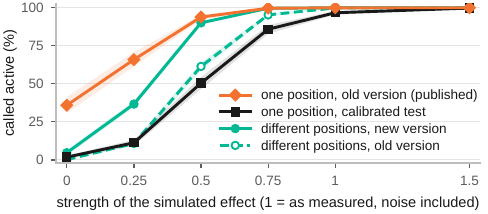}
\caption{\textbf{The calibrated test avoids false calls but needs stronger effects.} Share of groups of control wells called active after we add a simulated effect: the measured mean difference between a confirmed construct and the control wells, noise included, times the strength. In the screen, the calibrated test finds 50\% of these constructs (\cref{app:design}). ``One position'': placebos; ``different positions'': regrouped wells. Bands: 95\% intervals.}
\label{fig:power}
\end{figure}

\textbf{The calibrated test misses weak effects.}
Fewer constructs stay active (20\%) than have an effect (at least 33\%), because weak effects do not exceed the scores of the placebos.
Of the 792 constructs that a second construct confirms (about 110 of them by chance, \cref{app:neighbours}), the published test calls 81\% active and the calibrated test 50\%.
To measure this loss, we simulated active treatments by adding the measured mean differences of these constructs, noise included, to control wells at several strengths (\cref{fig:power}).
The calibrated test finds half of the groups at a strength of 0.50.
If the same wells stand in different positions, the old version of copairs finds half at 0.44 and the new one at 0.31; with 2\% false calls, as in the calibrated test, it is 0.36 (\cref{app:design}).
The gap between 0.50 and 0.36 is due to the fixed layout, where a weak similarity can come from the position.

\textbf{New positions remove the false calls, and several layouts per batch reduce them.}
If all wells of a screen, control wells included, get new positions on every plate, the new version of copairs is valid if the processing treats all wells alike (\cref{prop:valid}c): in \cref{fig:power} it calls 4.7\% of the groups active at strength 0 and 90\% at half strength.

A screen with fixed layouts can handle several of them in every batch, each time in a new random order, and compare a treatment with the same position of the other layouts (\cref{sec:calibrated}).
This is exact if the other treatments there have no effect and a position acts alike in all layouts of a batch (\cref{app:proofs}).
Even in a fixed order, 6 to 13\% instead of 12 to 88\% of the placebos have $p\le0.05$ in JUMP-lite (seven models), and 11 instead of 31\% among overexpressed genes (constructs: 29\%; \cref{app:design}).

\section{Discussion}
\label{sec:discussion}

\textbf{Report placebos, split cells by well, and vary positions.}
First, report the share and the scores of placebos next to those of treatments (our code contains a tool for this); if the control wells fill only a few columns, add several layouts that hold only control wells.
Second, compare treatments with several hundred placebos or with the same position of other layouts, or, if positions vary, leave out pairs that share one.
Third, split single cells by well, never at random, and prefer test wells that do not share a position with training wells.
Fourth, state the version of copairs, because the new one calls far more treatments and placebos active.
New screens avoid the problem if every plate gets its own random layout, control wells included, and all wells are processed alike; to leave out the edge is not enough, and one random layout for all plates is enough only for the calibrated test.
With fixed layouts, use several per batch, each time in a new random order; in simulations with four or five plates, six find as many effects as 24 (\cref{app:design}).

\textbf{The audited data remain useful.}
The published calls of the main set of compounds and of LINCS hold up, and so do the compounds of the reference plates that are active across laboratories, as only 1\% of the placebos are (\cref{app:data}).
Where many placebos are called active, we cannot tell which calls are due to the position; before a follow-up, a treatment should beat the placebos or be tested in a new position.

\textbf{The main limitation is that placebos speak only for the positions of control wells.}
Treatments stand in other positions; if we compare only wells at a similar distance to the edge, the minimum share falls from 56 to 47\% in the pilot and from 52 to 41\% on the reference plates (\cref{app:edge}, without treatments in several positions).
Among overexpressed genes, treated wells of one batch show position effects at all positions, though fewer are called active than placebos (19 against 28\%, \cref{sec:audit}); screens with one layout allow no such check.
In the JUMP gene screens the published whitening was fitted to the placebos as well, so our shares there may be too low (\cref{app:data}), and every position gets its reagent from one stock well, whose side effect would look like a position effect.
The calibrated test assumes that treatments without an effect score like placebos, which a fixed layout cannot prove.
Our eight analyses come from five publications and are no random sample; four of the five that call many placebos active use JUMP plates.
We tested no learned position correction \citep{yan2025cpdistiller} and trained only a small network on the single-cell task.

\section{Conclusion}
\label{sec:conclusion}
On a fixed layout, a high score may come from the treatment, or only from the position.
Placebos show how often the position alone is enough: five of eight published analyses call 13 to 49\% of them active.
The same check may serve any data set whose classes were recorded on different days or with different cameras, if control samples exist for each of these.

\section*{Impact Statement}
This paper examines how the community evaluates models and calls treatments active in cell screens.
Better evaluation can save follow-up experiments on false leads.
Our results could be misread as criticism of single data sets or their authors.
Anyone can audit these data sets, because their authors publish data, layouts, and code, and several of them warned of the problem that we measure.

\section*{Data and Code Availability}
All data that we used are public (\cref{app:data}).
The analysis code with its tests, the result files, and the dated plan are available from the corresponding author.

\section*{AI Disclosure Statement}
An AI assistant (Claude, Anthropic) searched the literature, wrote and tested the analysis code, ran the analyses, and drafted the text and figures under the direction of the author.
The author chose the question, checked the results, and takes responsibility for the content.
Safeguards against errors: published shares of active treatments and benchmark scores were reproduced, which for JUMP-lite showed an error in our first analysis that we then withdrew (\cref{app:plan}), most plans were written before the calculations, every script has tests, a script compares the numbers in the text with the result files, separate AI agents recalculated the main results from the raw data and reviewed the text in several rounds, and what we cite from recent papers was checked against their text.

\bibliography{refs}

\newpage
\appendix
\onecolumn
\section{On a Fixed Layout, Telling a Treatment from Its Position Needs an Assumption}
\label{app:proofs}

This section states the points of \cref{sec:chance,sec:calibrated,sec:repair} formally.
The profiles follow \cref{eq:model}.
Here it is enough that the noise is independent between plates; the wells of one plate may depend on each other.
The position effects may differ between layouts and batches; we omit these indices. \Cref{prop:replicates} supposes that they are the same on all $n$ plates.
A placebo has $\tau=0$, so its score comes from $\gamma_w$ and noise.

\begin{proposition}[Treatment and position cannot be separated on a fixed layout]
\label{prop:alias}
Let $w(t)$ be the position of treatment $t$, and let $\varphi$ test $\tau_t=0$ on a fixed layout with level $\alpha$ for every position effect in a class $G$.
If $G$ also contains the effects obtained by adding $\tau_t$ to $\gamma_{w(t)}$, then $\varphi$ has power at most $\alpha$ against $\tau_t$.
\end{proposition}
In words: a test that makes no assumption about the position cannot detect a treatment, because an effect of the position could have produced the same data.
Every test on a fixed layout therefore rests on an assumption about the position effects.
Placebos can check it, but only in positions where control wells stand.

\begin{proposition}[With enough replicate plates, nearly every placebo is called active]
\label{prop:replicates}
Let $S_n$ be the mean inner product between the $n$ wells of a group on $n$ plates, and let $p_n$ be its $p$-value when labels are exchanged between the group and $M$ control wells within each plate.
Let $\bar\gamma$ be the mean position effect of these $M+1$ wells.
If the noise has bounded second moments, then $p_n\to 0$ in probability for every placebo with $\|\gamma_w\|>\|\bar\gamma\|$.
\end{proposition}
Processing centres each plate, so $\bar\gamma$ is small in most screens, and nearly every placebo with a position effect becomes a false call once $n$ is large enough.
Among the knocked-out genes $\bar\gamma$ is not small, because their control wells stand in two columns and resemble each other (\cref{sec:audit}).
The new version of copairs exchanges labels in this way, and \cref{fig:audit}c shows the same behaviour for the mAP.
The old version draws one random list for all replicates that are ranked among equally many control wells, often a single list per treatment.
Its random scores are therefore averaged over fewer lists than the score itself and narrow more slowly, so its false calls grow more slowly with $n$.

\begin{proposition}[Three tests are valid]
\label{prop:valid}
Let the processing treat the compared wells alike.
(a)~\emph{Calibrated test.} Let $S(t)$ be the score of a treatment and $S_1,\dots,S_J$ the scores of $J$ groups without an effect. If these $J+1$ scores are exchangeable when the treatment has no effect, then the $p$-value of \cref{eq:calibrated} is valid for every score and every $n$.
(b)~\emph{Several layouts.} Let every batch hold $K$ layouts in a new random order, and let $\gamma$ depend on the position and on the place of the plate in the batch, but not on the layout itself. If no treatment at position $w$ has an effect, a test that permutes the layouts within batches at position $w$ is exact for every such $\gamma$.
(c)~\emph{New positions.} If the positions of all wells, control wells included, are drawn at random for every plate, a test that permutes labels within plates is exact for every $\gamma$.
\end{proposition}
All three follow one rule: exchange the units that the experiment assigned \citep{fisher1935design}.
With a fixed layout the assigned unit is the position on all plates and not the well on one plate.
Many published profiles are scaled or whitened on their control wells. A treated well without an effect and a control well are then not treated alike, and (a) and (c) hold only approximately.

\textbf{Proof of \cref{prop:alias}.}
Under \cref{eq:model} the distribution of the data depends on $\gamma_{w(t)}$ and $\tau_t$ only through their sum.
Let $P_{\gamma,\tau_t}$ be this distribution, and let $\gamma'$ equal $\gamma$ except for $\gamma'_{w(t)}=\gamma_{w(t)}+\tau_t$.
Then $P_{\gamma,\tau_t}=P_{\gamma',0}$.
The right side satisfies the null hypothesis, and $\gamma'\in G$ by assumption, so $\E_{\gamma,\tau_t}\varphi=\E_{\gamma',0}\varphi\le\alpha$. \hfill$\square$

The argument does not need an additive model.
It holds whenever each effect of the treatment has a position effect that produces the same distribution of the wells.

\textbf{Proof of \cref{prop:replicates}.}
Let $Y_{i0}$ be the well of the placebo on plate $i$, and $Y_{i1},\dots,Y_{iM}$ the control wells of this plate.
Write $Y_{iv}=\gamma_v+\varepsilon_{iv}$, where $\gamma_0=\gamma_w$ is the effect of the position of the placebo and the vectors $(\varepsilon_{i0},\dots,\varepsilon_{iM})$ are independent between plates, have mean zero, and satisfy $\E\|Y_{iv}\|^2\le C$.
Let $\bar\gamma=(M+1)^{-1}\sum_{v=0}^M\gamma_v$.

\emph{Step 1.} Let $U_1,\dots,U_n$ be independent vectors with common mean $\mu$ and $\E\|U_i\|^2\le C$, and let $V_n=\frac{2}{n(n-1)}\sum_{i<j}\langle U_i,U_j\rangle$.
From
\[
\langle U_i,U_j\rangle-\|\mu\|^2=\langle U_i-\mu,\mu\rangle+\langle U_j-\mu,\mu\rangle+\langle U_i-\mu,U_j-\mu\rangle
\]
we get $V_n-\|\mu\|^2=\frac2n\sum_i\langle U_i-\mu,\mu\rangle+\frac{2}{n(n-1)}\sum_{i<j}\langle U_i-\mu,U_j-\mu\rangle$.
The first sum has mean zero and variance at most $4C^2/n$.
The terms of the second sum have mean zero, are uncorrelated, and have second moments of at most $C^2$, so its variance is at most $2C^2/(n(n-1))$.
By Chebyshev's inequality, $V_n\to\|\mu\|^2$ in probability.

\emph{Step 2.} With $U_i=Y_{i0}$ we obtain $S_n\to\|\gamma_w\|^2$.
Exchanging the labels within plates replaces $Y_{i0}$ by $Y_{iv_i}$, where $v_1,\dots,v_n$ are independent and uniform on $\{0,\dots,M\}$.
Without conditioning on the data, the vectors $Y_{iv_i}$ are independent with mean $\bar\gamma$ and second moment at most $C$, so the permuted score $S_n^*$ converges to $\|\bar\gamma\|^2$ in probability.

\emph{Step 3.} Let $h=(\|\gamma_w\|^2+\|\bar\gamma\|^2)/2$. Since $p_n=\Pr(S_n^*\ge S_n\mid\text{data})$,
\[
\E p_n=\Pr(S_n^*\ge S_n)\le\Pr(S_n\le h)+\Pr(S_n^*\ge h)\to0,
\]
and $p_n\to0$ in probability by Markov's inequality.
A $p$-value from $B$ random scores, as in \cref{eq:p}, tends to its smallest possible value $1/(1+B)$. \hfill$\square$

The same steps cover every score that averages a bounded similarity over pairs of replicates, such as the cosine: the score and the permuted score concentrate around their expectations, so $p_n\to0$ whenever two wells in the position of the placebo are more similar on average than two wells drawn at random from their plates.

\textbf{Proof of \cref{prop:valid}.}
(a)~If the $J+1$ scores are exchangeable, the rank of $S(t)$ among them is uniform, up to ties, and ties only increase $p_{\mathrm{cal}}$; hence $\Pr(p_{\mathrm{cal}}\le\alpha)\le\alpha$.
Nothing in the argument depends on how a score is computed.
Exchangeability holds by design if treatments and groups without an effect were assigned to their positions at random once, and is an assumption otherwise.
The $p$-values of different treatments share the reference groups.
\citet{bates2023conformal} show that such $p$-values are positively dependent in a way that keeps the Benjamini--Hochberg procedure valid when the scores are independent. In a screen, scores from one layout share their control wells, so this holds only approximately.
(b)~Let $Y_{bk}$ be the well at position $w$ in batch $b$ on the plate of layout $k$.
If no treatment at $w$ has an effect, $Y_{bk}$ depends on $k$ only through the place of the plate in the batch.
This place is random, so the $K$ wells of a batch are exchangeable, independently between batches, and permuting their labels leaves the distribution of the data unchanged.
(c)~If positions are drawn at random for every plate, the wells of a group without an effect and the control wells of the same plate are exchangeable, independently between plates. In (b) and (c) the permutation test is therefore exact. \hfill$\square$

If other treatments at position $w$ do have effects, the test in (b) compares a treatment with wells that vary more than its own.
We examined this in simulated screens (settings: \cref{app:design}) with twelve layouts, five replicate plates, and effects whose standard deviation equals the noise of one well.
With the cosine similarity, treatments without an effect had $p\le0.05$ in 9\% of the cases when one in five treatments had an effect, and in 18\% when one in two did.
Dividing every profile by the square root of its length, not by its length, lowers these shares to 4 and 3\%.
With this version, which we use, the share is at most 5.4\% in all nine cases (effects of 0.3, 0.6, and 1.0 times the noise in one fifth, one half, and four fifths of the treatments), and the test finds as many effects as with the cosine to within 2 points.

\section{Public Files Are Enough to Reproduce the Eight Analyses}
\label{app:data}

\Cref{alg:audit} lists the steps of the audit.
All layouts, result tables, and profiles are public, except the whitened profiles of LINCS.
We started from the processed profiles of each publication unless stated otherwise, so scaling, feature selection, and batch correction are those of the authors, and repeated the test with their settings.
The \emph{level} below is the false discovery rate that the publication allows.

\begin{algorithm}[ht]
\caption{Placebo audit of a published analysis}
\label{alg:audit}
\begin{algorithmic}[1]
\STATE Process the measured features like the publication: scale each plate, select features, correct for batches.
\STATE Score every treatment by the mAP of its wells, each of which ranks the others among the control wells of its own plate (\cref{eq:map}).
\STATE Compare the scores with random scores to obtain $p$-values (\cref{eq:p}), and check that the share $c$ of active treatments matches the publication. The largest $p$-value that is called active is the cut-off $\alpha$.
\STATE Take one position with control wells at a time: give the control wells in this position on all replicate plates one made-up name, score them among the other control wells, and call them active if their $p$-value does not exceed $\alpha$. The share called active is $f$ (\cref{eq:f}).
\STATE Repeat step 4 with the same control wells in groups whose positions differ.
\STATE Report the share called active among treatments, placebos, and regrouped wells.
\end{algorithmic}
\end{algorithm}

\textbf{JUMP pilot} \citep{chandrasekaran2024pilot}. We use eight sets of four replicate plates, all with the standard cell density and without antibiotic: 306 compounds and 305 CRISPR guides in two cell lines (A549 and U2OS) at two times. We leave out the four sets with overexpressed genes, because each gene fills two positions there; in our sets, this holds only for 14 compounds and 15 guides. The ``2,444 treatments'' of \cref{tab:analyses} are pairs of a treatment and one of the eight conditions. The test is that of an early version of copairs: it computes a $p$-value for every well and combines these by their geometric mean. The level is 5\% in every set. All 2,444 published mAP values of these sets agree with ours to four decimals, and the shares called active agree to within 0.4 points; the random lists of the publication have no fixed seed. Placebos are the 64 positions of untreated wells (compounds) and the 60 positions of control guides that are present on all plates (guides). In one set (compounds, U2OS, 24 hours) one plate lacks 83 wells, so 61 compounds and 14 placebos have three wells. Each control guide fills two positions. Groups of four wells with one guide are called active in 17 to 50\% of the cases if they share a position, and in 0 to 3\% if they come from both.

\textbf{JUMP reference plates and main compounds} \citep{chandrasekaran2026compounds}. The reference plates carry the same 301 compounds. Eleven laboratories of the consortium measured them, in most but not all batches, ten of them in one layout and one on plates with 1,536 wells. We use the 97 plates of the seven laboratories that the publication analyses together, all in this one layout, 4 to 25 per laboratory. ``2,106 treatments'' are pairs of a compound and a laboratory; one compound is missing in one laboratory. The placebos are 453 positions of single laboratories; five of these positions hold control wells on only some of the plates. The publication calls 77\% of the compounds active within a laboratory but only 51\% across laboratories, which looks like a loss of reproducibility. Placebos show this gap as well, 49 against 1\%, because position effects differ between laboratories, and the minimum share of \cref{eq:remaining} is similar, 54\% (46--60) within laboratories and 51\% (48--54) across them, or 43 and 50\% if wells are compared only within the same ring (41\% within laboratories without the compounds in several positions, \cref{app:edge}). The 54\% pool the seven laboratories, in which 19 to 93\% of the placebos are called active. If every laboratory is bounded on its own, the mean of the seven minimum shares is 47\% (33--58), because the laboratory with 93\% says little about its compounds.

The main set holds 112,462 compounds from nine laboratories, and most replicates of a compound stand in different positions: 16\% of the pairs of replicates share one (without a compound that fills 1,587 wells and supplies about half of all pairs). Placebos therefore do not apply. We instead shuffled the names within every plate (0.6\% called active), and we let the treated wells of one position exchange their names between the plates of a laboratory (0.7\%). The publication states that its data needed no correction for the plate layout, and for the main set our checks agree. The level is 10\% for both sets. The average precision of over 99.9\% of the wells agrees with the published value to four decimals, and more than 99.7\% of the calls agree.

Two properties could protect the main set: the replicates of a compound change their positions, and all but 39 compounds have replicates in two or more laboratories, whose position effects differ. To separate the two, we grouped control wells by their position. On four plates of one laboratory, the test calls 0.6, 1.7, 3.5, 4.7, 4.9, 5.9, 6.1, 10.5, and 16.7\% of these groups active in the nine laboratories, and at most 0.13\% after regrouping. On plates of four laboratories it calls only 0.05\% active. We then took the plates on which each compound really stands and grouped control wells on them: 1.5\% of these groups are called active if they share a position, as in a fixed layout, and 0.03\% if they do not. The cut-off is 1.5\% as well, so the spread over laboratories alone would keep the false calls within what the cut-off allows on average. It would not for the 47\% of the compounds that stand in three laboratories (3.1\%), half of which have four replicates in one of them. The changing positions remove most of the rest. The control wells can show this only for few positions: on 97\% of the plates with 384 wells, all of them stand in columns 2 and 23, and on 85\% of those with 1,536 wells in four columns.

\textbf{JUMP gene screens} \citep{chandrasekaran2025genes}. The screens hold 13,739 overexpressed constructs on five replicate plates and 7,971 knocked-out genes on five or seven. Nearly all of them stand in one position of one layout; 74 constructs and 404 genes stand in two or three such places. Among them are 77 genes of other layouts on one plate that is named like layout 2; we kept this plate with layout 2. The published processing subtracts from every well the mean of its position over all plates, removes the effect of the cell number, scales each plate, selects features, whitens the profiles on the control wells, and corrects for batches. The level is 10\%. Scores agree to four decimals, and our run calls 57 and 70\% active, like the publication.
In the screen of overexpressed genes, all plates of a layout belong to one batch (one layout is spread over two), and most batches hold four layouts. In the screen of knocked-out genes, the plates of a layout are spread over four to six batches. Placebos took part in the whitening, so they may look more ordinary than a treated well without an effect, and their share called active may be too low.

The placebos of the overexpressed genes are the 657 positions of four control constructs that are left after the authors remove wells with a low infection rate. What a control well holds explains few of the calls: ranked among the control wells with another construct, groups of wells with one control construct are called active in 38\% (32--44) of the cases if they share a position, like the placebos, and in 7\% (4--11) if they do not. If the wells of one position are ranked only among wells with the same construct, 16\% (13--20) are called active, against 23\% (19--28) with as many wells of the other constructs; both shares are lower because so few wells are left for the ranking.

\textbf{Treated wells of one batch resemble each other in one position, but less than placebos do.} In the screen of overexpressed genes, 6\% of the mixtures are called active, but 36\% of the placebos. This gap could arise because each batch has position effects of its own, because each layout is filled from its own stock plates, or because control wells are special. The nine batches with four layouts let us separate the first reason from the other two. From the plates of each batch we drew four sets at random, each with one plate of every layout, and took groups of four treated wells with four different constructs from one position of a set. These wells share a batch but neither a construct nor a stock plate. The layouts of a batch hold different numbers of control wells (8 to 28), and the published test is less strict for a group with several such numbers (``Test software'' below). We therefore left out control wells at random until the four plates of every group had equally many, as many as the plate with the fewest in the batches of the group. We drew the sets and the control wells ten times and give means over these draws.

The published test, at its cut-off, then calls 19\% (14--25) of these groups active (about 7,000 in each draw), but only 0.8\% (0.6--0.9) if the four wells come from four batches and 0.6\% (0.5--0.8) if the names of the wells are shuffled within every plate. Each batch thus has position effects of its own, which mixtures from several batches miss: with equally many control wells on every plate, the test calls 1.2\% (1.0--1.4) of the mixtures active, and the 6\% above arise because most mixtures meet several numbers of control wells. The position effects of a batch reach the whole plate: in each of the 368 positions with treated wells (all 12 batches), two such wells from two layouts of a batch are on average more similar to each other than to wells in other positions (mean cosine over all positions 0.069 against 0.008), whereas for wells from two batches the two values are nearly equal (0.010 and 0.008).

Of the placebos on four plates of one layout, 28\% (23--33) are called active, more than of these groups in eight of the nine batches. (With all control wells the four shares are 35, 5, 3, and 30\%; the first three rise more because these groups then meet several numbers of control wells.) The positions of the control wells do not explain the difference, because it appears in every part of the plate: 49, 34, 26, and 18\% of the placebos and 43, 22, 14, and 9\% of the groups are called active in the outermost ring of wells, in the second ring, in rings three and four, and further inside. What only the wells of a placebo share therefore probably adds to their similarity: their layout with its stock plate, perhaps also the order in which the plates were handled, and their content.

Our reference is the placebos, because the replicates of a construct share a layout and its stock plate as well; this is also the strictest choice. On four plates the published test calls 50\% (45--55) of the constructs of these batches active. By \cref{eq:remaining}, up to 38\% of these calls may be false with placebos as the reference and up to 23\% with the groups from one batch. With mixtures it would be at most 5\% (on five plates, where 57\% are called active).

These groups also show that the calibrated test (\cref{eq:calibrated}) keeps treated wells without a common treatment out: on four plates, with placebos as the reference and a cut-off of 0.013, it calls 0.4\% (0.2--0.6) of the groups active and 15\% of the constructs.

The placebos of the knocked-out genes in \cref{tab:analyses} are the 514 control positions of 25 layouts, which hold non-targeting guides or no guide. Of the 14 that stand outside columns 2 and 23, the published test calls 4 active, and of the other 500 only 2. Two other layouts, 12 and 27, hold 358 control positions all over the plate, and 17\% (13--21) of these placebos are called active, but only 1\% of the regrouped wells. There, most other control wells stand outside columns 2 and 23, and the test calls 21 of the 40 placebos in these two columns active. In the usual layouts such placebos pass so rarely because they resemble the other control wells, which stand in the same two columns. The last layout, 28, holds only control wells, on seven plates. We gave these wells the arrangement of each of the 25 usual layouts in turn: every plate of layout 28 took the place of one plate of the usual layout, the wells in the positions of its control wells served as control wells, and each position of a gene became a placebo. Of these 7,899 placebos, 44\% (40--48) are called active: 56\% of those without a guide and 31\% of those with a non-targeting guide. If the wells of a group stand in different positions but all hold the same content, like the wells of a placebo, 15\% are called active, and 9\% with any content. The minimum share of 47\% in \cref{tab:analyses} uses the 44\%; with the 31\% it is 56\% (50--62), and with the 56\% it is 31\%. This is one layout, so its interval covers other positions but not other layouts.

The plates of a usual layout differ in their number of control wells (20 to 31, and 262 on the plate that is named like layout 2), which makes the published test less strict (``Test software'' below). If we keep only the control positions that all plates of a layout share and set the cut-off anew (0.055 instead of 0.070), it calls 55\% (52--58) instead of 70\% of the genes and 22\% (19--26) instead of 44\% of the placebos of layout 28 active, but only 3\% instead of 15\% of the groups with the same content in different positions. The minimum share is then 42\% (37--47). The same step lowers the share called active from 14 to 4\% (2--6) for the shuffled names and from 17 to 11\% (8--15) for the placebos of layouts 12 and 27; no placebo of the usual layouts is called active. The plates of a mixture come from several layouts, so we also left out control wells at random until all of them had equally many: the share falls from 15 to 5\% (4.7--5.3).

\textbf{Proteins} \citep{kalinin2025map}. Four plates of the pilot (compounds, A549, 24 hours) were also measured with nELISA, which measures the amounts of 191 secreted proteins \citep{dagher2025nelisa}. We scale the released profiles of every plate by their median and their median absolute deviation, and we test the 300 compounds that proteins and images hold equally often. The level is 5\%. If each well is ranked among the control wells of its own plate, our run calls 39\% of the compounds active, like the publication; the public code uses the control wells of all four plates and gives 40\%, and 17\% of the placebos. The publication also analyses the images of these plates. Our run agrees with it here as well (72\%), and calls 22\% (13--33) of the placebos active, but we do not count this ninth analysis, because the pilot already contains the same images.

\textbf{LINCS} \citep{kalinin2025map}. The set holds images of A549 cells treated at 10~\textmu M, on 136 plates of 28 layouts: 26 layouts with five plates, one with four, and one with two \citep{way2022morphology}. The whitened profiles were not available to us, so we repeated the published processing and applied each of its rules for features (little variance, correlation above 0.95, missing values, block list) to all features. We test all 1,558 compound samples at this dose, and the publication reports 1,327 compounds; both call 34\% active. The whitening is fitted on control wells. To avoid testing a placebo on wells that define the whitening, we leave out one control position of every layout at a time, fit the whitening on the other control wells, and test the position left out. The level is 5\%. The 24 control wells of a plate stand in three blocks, so placebos could miss position effects elsewhere. But mixtures, which stand where the compounds stand, are called active in only 0.7\% (0.4--0.9) of the cases. Without the whitening and with a new cut-off (0.032 instead of 0.017), 7.0\% (4.5--10.0) of the placebos and 65\% of the compounds are called active; here we left out 7 of 1,026 features by the rule of \cref{app:corrections}, because the scaling had turned them into values of up to $10^{18}$; the largest value of the other features in the wells of this test is about 550.

\textbf{L1000} \citep{subramanian2017l1000}. The LINCS 2020 release of the Connectivity Map averages replicate wells to \emph{signatures}; 98\% of the compound signatures and 96\% of the vehicle signatures with replicates come from one position. The release processes vehicle wells, which hold only the solvent, like the wells of a compound, so its vehicle signatures are placebos. We use the vehicle signatures with three replicates in one position and the compound signatures of this kind from the same batches. L1000 publishes no test and no list of active compounds; its documentation calls a signature ``gold'' if the 75th percentile of the correlations between its replicates is at least 0.2 and at most 5\% of all profiles are more similar to a replicate than the other replicates are \citep{clue2026glossary}. The first condition, which measures how well replicates agree, is met by 34.2\% (31.4--37.4) of 14,391 vehicle signatures and 46.6\% (43.7--49.8) of 268,426 compound signatures, both conditions by 21.6\% (19.7--23.7) and 38.8\% (36.1--41.7). Vehicle signatures from the outer columns 1 and 24 meet the first condition in 50 and 54\% of the cases, those from the inner columns 7 to 13 in 21 to 30\%.

To regroup wells we read the single wells of the 13,741 vehicle signatures whose plates hold at least three vehicle wells, calculated the rank correlations over the 978 measured genes, and took their 75th percentile with the interpolation of MATLAB, which fits the release: 32.0\% (28.9--35.2) meet the first condition within one position and 15.9\% (13.4--18.6) when positions differ; three different compounds in three positions meet it in 11.0\% (9.7--12.4) of the cases. The gene labels of the public file with single control wells are in the wrong order; we restored the order and checked it against the table of the release ($r=0.996$ between our replicate correlations and theirs).

\textbf{Groups without a treatment.} The wells of a regrouped group stand in different positions. Only among the main compounds and in the older sets of \cref{app:further}, where we regrouped the wells at random within every plate, may two of them share one by chance. We regrouped the control wells ten times (twice for the new version of copairs and in the older sets; once for the main compounds, for L1000, for each arrangement of layout 28, for each draw of plates in \cref{tab:replicates}, and for \cref{tab:tests}) and give the share over all repeats. Shuffled names are shuffled within every plate, so a group keeps the plates of a treatment. A mixture takes its wells from one position on plates of different layouts. Among the overexpressed genes these plates nearly always belong to two to five batches, whereas the plates of a placebo belong to one (one layout: two), and chance decides how many wells of a mixture share a batch. Among the knocked-out genes we took plates with different replicate numbers, so the wells of a mixture nearly always come from different batches. We formed the mixtures ten times in the gene screens and in LINCS (twice for the new version). A mixture can have fewer wells than a treatment, because not every plate holds a treated well in every position: of about 16,100 mixtures of overexpressed genes in each of the ten arrangements, about 7,400 have five wells. This matters little for the published test: of the mixtures with two, three, four, and five wells, it calls 8, 7, 6, and 6\% active. With equally many control wells the shares are 4, 2, 1, and 1\%.

\textbf{Measured and simulated data.} The shares and scores of treatments, placebos, regrouped wells, mixtures, shuffled names, and made-up classes come from measured wells; such a group changes the names of wells and leaves their profiles as they are. Artificial data enter in five places, and each is marked there.
(1)~For \cref{fig:power}, \cref{tab:power}, and the text about them we add measured mean differences of constructs, which contain noise, to the measured profiles of control wells; at strength 0 nothing is added.
(2)~The comparison of six with 24 layouts per batch (\cref{sec:discussion}) rests on simulated screens (\cref{app:design}).
(3)~We chose the similarity of the exact test with simulated screens (\cref{app:proofs}).
(4)~We checked the calculation of \cref{eq:remaining} on simulated screens (``Minimum share'' below).
(5)~For the rows ``Random numbers'' in \cref{tab:ranking} we replace the profiles by random numbers to check the scores.
The random scores that every test draws (\cref{eq:p}) are part of the test and not listed here.

\textbf{Intervals.} All 95\% intervals of shares come from a bootstrap over the units that share an error: whole layouts if a set has many, the seven laboratories for the reference plates, positions and treatments for the other sets with one layout, and batches for the groups from one batch. Exceptions are \cref{tab:distance,tab:replicates} and \cref{fig:audit}c, which resample positions on the reference plates, \cref{tab:cells}, which resamples classes, RxRx1, which resamples 11 sets of experiments, the main compounds and the constructs and genes in two places, which resample treatments or groups, and the regrouped wells of the pilot in \cref{tab:tests}, which resample the groups. The placebos of layouts 12 and 27 resample their positions, the regrouped wells of layout 28 its 25 arrangements, and the regrouped wells of \cref{tab:replicates} and \cref{fig:audit}c the three laboratories or the four conditions of the pilot, so the last intervals show little more than the range of these few values. Layouts and laboratories are resampled for treatments and placebos together, so the interval of the minimum share contains their common error. Where all or none of the groups are called active, we give the exact binomial limits, for regrouped wells with the number of groups of one regrouping. The intervals of a set with one layout describe other positions on the same plates and not a new experiment. All calculations use the values before rounding.

\textbf{Minimum share.} \Cref{eq:remaining} assumes that treatments without an effect are called active as often as placebos. To check the calculation, we simulated 100 screens with four plates of 384 wells, 64 control wells and 80 treatments in random positions, 30 features, a position effect of 0.35 times the noise, and no treatment effect, and tested the mean similarity of a group with labels exchanged within plates: 39.7\% of the treatments and 39.5\% of the placebos had $p\le0.05$, a difference of 0.1 points before rounding ($-1.5$ to 1.7). In real screens the control positions may be special, which \cref{app:edge} examines.

\textbf{Test software.} We wrote our own implementation of the published tests, checked it against the published scores as stated above, and ran it with 200,000 random scores (100,000 for the main compounds, for the reference plates across laboratories, and for the groups with one guide in the pilot; 20,000 for genes in two places). ``New version'' is version 0.7 of copairs with its default test and 5,000 random scores (2,000 in \cref{tab:replicates,tab:power} and for the main compounds, of which we tested a random sample of 2,000). Three parts use version 0.7 with its option ``copied'', which draws the random scores like the old version: the groups with one control construct (20,000 random scores, also for the new version), the calls in JUMP-lite (\cref{tab:ranking}; 10,000), and the sets of \cref{app:further} (100,000 for both versions, in RxRx1 2,000). \Cref{eq:p} is the $p$-value of the new version; the old one counts only the random scores above $S(t)$, which matters for ties, as on two plates.

If the plates of a group hold different numbers of control wells, the old version averages one random list per number. Its random scores then vary less, so the test is less strict. This concerns 81\% of the main compounds, nearly all knocked-out genes, most mixtures, and two laboratories of the reference plates. The laboratory in which 93\% of the placebos are called active is one of them; with equally many control wells on all of its plates the share is 73\%.

\textbf{Compute.} All analyses ran on one machine with four CPU cores and 15~GB of memory; none needed a GPU. The longest single runs took about one hour.

\section{The Analyses Followed a Dated Plan, with the Exceptions Listed Here}
\label{app:plan}
We kept a dated plan. For most analyses it names, before the first run, the data, the groups, the outcome, and how we would read it, and it records every later change with its reason.
The plan was not registered publicly; it is available together with the code.
These are the main exceptions.
(1)~In the gene screens, the plan let the mixtures decide about false calls. For the overexpressed genes we decide with the placebos instead (36 against 6\% called active), because mixtures combine wells from several batches and so miss the position effects of each batch (\cref{sec:audit}). We saw this reason only after the result, and then tested it with the groups from one batch (\cref{app:data}).
(2)~The analyses of the pilot, of LINCS, and of two image models in JUMP-lite repeat earlier, simpler analyses whose results we knew.
(3)~The minimum share (\cref{eq:remaining}), the calibrated test, the comparison within one control construct, the genes in two places, the repaired score, and the measure ``among the 5\% most similar'' in \cref{sec:repair} were added after the first results of the audit.
(4)~We withdrew a first analysis of JUMP-lite because we had whitened single plates and not whole batches; the benchmark scores in this paper come from the processing of its authors, with one change for the repaired score (\cref{app:ranking}).
(5)~The variant of the exact test in \cref{app:proofs}, its blocks of about six layouts (\cref{app:design}), and the scaling on control wells were chosen in a simulation and on control wells, after results for treated wells with the cosine had been seen. The same control wells give the shares of 6 to 13\% in \cref{sec:repair}; without the blocks and the scaling, 7 to 23\% had passed. The numbers in \cref{app:proofs} come from a later repetition with the settings of \cref{app:design}.
(6)~The first runs of the analysis of replicate numbers (\cref{fig:audit}c) preceded its entry in the plan, and we had seen parts of the edge check (\cref{app:edge}) and of RxRx1 (\cref{app:further}) before we planned them. RxRx1 passed the check that the plan had fixed for it, but we do not count it as evidence for random positions, because its features show no position effect.
(7)~The older sets in \cref{app:further}, the simulation in \cref{app:data}, the one with an effect of every layout in \cref{app:design}, and two details in \cref{app:cells}, the errors that go to nearby wells and the targets with one compound, were added without a reading fixed in advance.
(8)~After the first complete version of this paper, separate AI agents repeated the analyses. Their results led to changes that we made with the results in view: one set of rules for the groups of all analyses, the ranking of proteins within their own plate, the three layouts of the knocked-out genes with control wells all over the plate, other intervals, the estimate from second constructs, the nine numbers as a baseline for the published network, the features left out in \cref{app:corrections}, which reversed the effect of the position means, the equal numbers of laboratories and control wells in \cref{app:replicates}, the scoring of the calibrated test, the treatments and the number of permutations in the comparison of image models, the comparison of the two designs at equal error (\cref{app:design}), and ten arrangements of the mixtures instead of one.
(9)~For the same reason we added analyses: the shares by ring for the whole pilot and the test without the wells of the two outer rings (\cref{app:edge}), the minimum share by laboratory, the groups of treated wells from one batch, for which we left out control wells after a first comparison with unequal numbers, the other checks with equal numbers of control wells, the control wells of the main compounds on plates of several laboratories (\cref{app:data}), the calibrated test on L1000 (\cref{app:neighbours}), and, in the simulations of \cref{app:design}, placebos as donors and the power at a false discovery rate of 10\%. The plan lists the numbers before and after.

\section{The New Version of copairs Calls More Placebos Active}
\label{app:newversion}
\begin{figure}[!ht]
\centering
\includegraphics{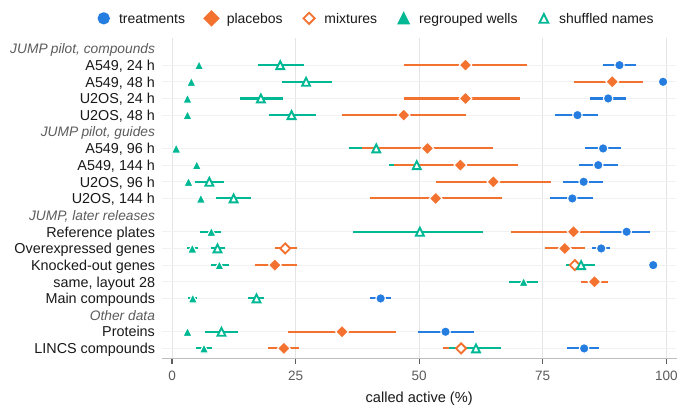}
\caption{\textbf{The new version of copairs calls 21 to 81\% of the placebos active in the six analyses that have placebos.} Share of groups called active, with 95\% intervals from resampling layouts, laboratories, or positions, for the seven analyses of \cref{fig:audit}a that have a $p$-value. The eight conditions of the pilot, shown one by one, range from 47 to 89\%; in layout 28 of the knocked-out genes the share is 85\%.}
\label{fig:newversion}
\end{figure}

\Cref{fig:newversion} repeats \cref{fig:audit}a with the new version of copairs, and \cref{tab:audit} gives the numbers for both versions.
Seven of the eight analyses use copairs, the pilot in an early version.
Six of them have placebos, and in all six the new version calls more placebos active than the published test.
The shared position is again the reason: the new version calls only 3 to 10\% of the regrouped wells active, close to its cut-offs, which lie between 0.025 and 0.097.
Among the overexpressed genes, regrouped wells that also hold the same control construct are called active in 23\% (17--29) of the cases, probably because the four control constructs differ slightly from each other; in one position the share is 72\%.

Treated wells can be called active without a shared position if all of them differ from the control wells, and the new version reacts to this difference more strongly as well.
With shuffled names it calls 9 to 83\% of the groups active, the largest share among the knocked-out genes.
In layout 28, whose wells we arranged like those of the other layouts (\cref{app:data}), it calls 61\% of the groups from different positions active, and 71\% if they also hold the same content.

In LINCS, where the published test calls 0.1\% of the placebos active, the new version calls 23\% of them active, and 61\% of the groups with shuffled names.
In the main set of compounds it calls 17 instead of 0.6\% of the shuffled names active.
The good results of these two analyses thus depend on the published test and, in LINCS, on the whitening (\cref{app:cause}), and not only on the design of the screens.

\begin{table}[!ht]
\caption{Share of groups called active, in \% with 95\% intervals. A group is called active if its $p$-value does not exceed the largest $p$-value that is called active among the real treatments. These are the numbers of \cref{fig:audit}a and \cref{fig:newversion}. ``Images, same wells'' are the images of the wells whose proteins were measured; they belong to the pilot (\cref{app:data}). The new version ran on a random sample of 2,000 main compounds; for the published test, which ran on all 112,462, we give no intervals. In the pilot, among the proteins, and in layouts 12 and 27, regrouped wells have no interval, because the repeats use the same wells and one or two layouts leave no other unit to resample. In layout 28, the regrouped wells hold the same content; with any content the shares are 9 and 61\%. Most mixtures, nearly all knocked-out genes, and their shuffled names meet different numbers of control wells, which makes the published test less strict (\cref{app:data}): with equal numbers it calls 1 instead of 6\% of the mixtures of overexpressed genes active, 5 instead of 15\% of the mixtures of knocked-out genes, and 4 instead of 14\% of their shuffled names. For L1000, \cref{fig:audit}a shows the regrouped single wells. A dash marks groups that do not exist or that we did not test.}
\label{tab:audit}
\centering
\footnotesize
\setlength{\tabcolsep}{8pt}
\begin{tabular}{@{}lrrrrr@{}}
\toprule
 & treatments & placebos & regrouped wells & mixtures & shuffled names \\
\midrule
\multicolumn{6}{@{}l}{\emph{Published test}} \\
\quad Pilot, all eight conditions & 71 (68--73) & 33 (27--38) & 0.2 & -- & 8 (7--9) \\
\quad Pilot, compounds, A549, 24 h & 76 (71--80) & 31 (20--42) & 0.0 & -- & 4 (2--6) \\
\quad Pilot, compounds, A549, 48 h & 95 (93--98) & 69 (56--80) & 0.3 & -- & 13 (9--17) \\
\quad Pilot, compounds, U2OS, 24 h & 77 (73--82) & 38 (27--50) & 0.3 & -- & 7 (5--10) \\
\quad Pilot, compounds, U2OS, 48 h & 66 (61--71) & 19 (9--28) & 0.3 & -- & 3 (1--5) \\
\quad Pilot, guides, A549, 96 h & 68 (63--73) & 20 (10--30) & 0.2 & -- & 14 (10--18) \\
\quad Pilot, guides, A549, 144 h & 68 (63--73) & 18 (8--28) & 0.0 & -- & 21 (17--26) \\
\quad Pilot, guides, U2OS, 96 h & 67 (62--72) & 50 (38--63) & 0.8 & -- & 3 (1--5) \\
\quad Pilot, guides, U2OS, 144 h & 48 (42--53) & 17 (8--27) & 0.0 & -- & 2 (1--4) \\
\quad Reference plates & 76 (69--84) & 49 (31--68) & 0.4 (0.0--1.0) & -- & 8 (4--13) \\
\quad Overexpressed genes & 57 (54--61) & 36 (31--41) & 0.1 (0.0--0.2) & 6 (5--7) & 0.3 (0.2--0.5) \\
\quad Knocked-out genes & 70 (67--73) & 1.2 (0.3--2.2) & 0.1 (0.1--0.2) & 15 (14--16) & 14 (11--17) \\
\quad Knocked-out genes, layouts 12 and 27 & -- & 17 (13--21) & 1.1 & -- & -- \\
\quad Knocked-out genes, layout 28 & -- & 44 (40--48) & 15 (13--17) & -- & -- \\
\quad Main compounds & 15 & -- & 0.0 & -- & 0.6 \\
\quad Proteins & 39 (33--45) & 13 (5--20) & 0.0 & -- & 2 (1--4) \\
\quad Images, same wells & 72 (67--77) & 22 (13--33) & 0.0 & -- & 4 (2--7) \\
\quad LINCS compounds & 34 (30--37) & 0.1 (0.0--0.4) & 0.0 (0.0--0.5) & 0.7 (0.4--0.9) & 0.1 (0.0--0.4) \\
\quad L1000 & 47 (44--50) & 34 (31--37) & -- & -- & -- \\
\quad L1000, single wells & -- & 32 (29--35) & 16 (13--19) & -- & -- \\
\addlinespace
\multicolumn{6}{@{}l}{\emph{New version of copairs}} \\
\quad Pilot, all eight conditions & 87 (86--89) & 60 (55--66) & 4 & -- & 25 (24--27) \\
\quad Pilot, compounds, A549, 24 h & 91 (87--94) & 59 (47--72) & 5 & -- & 22 (17--27) \\
\quad Pilot, compounds, A549, 48 h & 99 (98--100) & 89 (81--95) & 4 & -- & 27 (22--32) \\
\quad Pilot, compounds, U2OS, 24 h & 88 (85--92) & 59 (47--70) & 3 & -- & 18 (14--23) \\
\quad Pilot, compounds, U2OS, 48 h & 82 (77--86) & 47 (34--59) & 3 & -- & 24 (20--29) \\
\quad Pilot, guides, A549, 96 h & 87 (84--91) & 52 (38--65) & 0.8 & -- & 41 (36--47) \\
\quad Pilot, guides, A549, 144 h & 86 (82--90) & 58 (45--70) & 5 & -- & 50 (44--55) \\
\quad Pilot, guides, U2OS, 96 h & 83 (79--87) & 65 (53--77) & 3 & -- & 8 (5--10) \\
\quad Pilot, guides, U2OS, 144 h & 81 (76--85) & 53 (40--67) & 6 & -- & 12 (9--16) \\
\quad Reference plates & 92 (87--97) & 81 (69--93) & 8 (6--10) & -- & 50 (37--63) \\
\quad Overexpressed genes & 87 (85--89) & 79 (75--84) & 4 (3--5) & 23 (21--25) & 9 (8--11) \\
\quad Knocked-out genes & 97 (97--98) & 21 (17--25) & 10 (8--11) & 81 (80--83) & 83 (80--86) \\
\quad Knocked-out genes, layouts 12 and 27 & -- & 40 (35--45) & 7 & -- & -- \\
\quad Knocked-out genes, layout 28 & -- & 85 (83--88) & 71 (68--74) & -- & -- \\
\quad Main compounds & 42 (40--44) & -- & 4 (3--5) & -- & 17 (15--19) \\
\quad Proteins & 55 (50--61) & 34 (23--45) & 3 & -- & 10 (7--13) \\
\quad Images, same wells & 92 (89--95) & 64 (52--75) & 2 & -- & 23 (19--28) \\
\quad LINCS compounds & 83 (80--86) & 23 (19--26) & 6 (5--8) & 58 (55--62) & 61 (56--67) \\
\bottomrule
\end{tabular}

\end{table}

\FloatBarrier
\section{Similarity Falls with the Distance between Wells, and after the Published Correction Cell Counts Explain Few False Calls}
\label{app:cause}
Control wells have shown effects of their position before: in some of the 64 positions of the untreated wells of BBBC022 \citep{gustafsdottir2013multiplex}, on 96\% of the tested L1000 plates \citep{lachmann2016detection}, in 45\% of the intensity features of another image data set \citep{pearson2022statistical}, and in the JUMP pilot (\cref{app:tests}).
\Cref{tab:distance} gives the similarity of two control wells by the distance between their positions.
In both gene screens we compare only wells with the same construct or guide, except in layout 28.
In the pilot, nearly all neighbouring control wells hold different guides, so its 47\% is probably too low: neighbours with the same guide keep 58\% (41--75), but this value rests on 8 pairs of positions.
In 25 layouts of the knocked-out genes, nearly all control wells stand in two columns and resemble each other at nearly every distance (the low value for direct neighbours rests on 22 pairs of positions), so we use layout 28, whose control wells fill the plate.
In LINCS, the whitening removes most of the position effects: without it, the published test calls 7.0 instead of 0.1\% of the placebos active (\cref{app:data}).

\begin{table}[!ht]
\caption{Mean similarity $\times100$ (cosine; for L1000 the rank correlation) of two control wells on two replicate plates of one layout, by the distance between their positions, with 95\% intervals. A distance of 1 is the next well in the same row or column. The last column shows how much direct neighbours keep of the similarity that a shared position adds (without an interval for L1000). For the overexpressed genes, neighbours exceed wells more than six positions apart by $6.6-1.6=5.0$ and wells in one position exceed them by $10.1-1.6=8.5$, so neighbours keep $5.0/8.5=59\%$.}
\label{tab:distance}
\centering
\scriptsize
\setlength{\tabcolsep}{3.4pt}
\begin{tabular}{@{}lrrrrrr@{}}
\toprule
 & \multicolumn{5}{c}{distance of the two positions (wells)} & neighbours \\
\cmidrule(lr){2-6}
 & same position & 1--1.5 & 2--3 & above 3--6 & more than 6 & kept (\%) \\
\midrule
JUMP pilot, compounds & 28.2 (26.0--30.5) & 16.7 (15.1--18.4) & 14.9 (13.6--16.2) & 10.2 (9.4--11.0) & $-$3.6 ($-$3.9 to $-$3.2) & 64 (59--69) \\
JUMP pilot, guides & 23.8 (21.8--26.1) & 10.2 (8.9--11.6) & 9.1 (8.1--10.1) & 2.6 (2.0--3.2) & $-$1.6 ($-$1.8 to $-$1.4) & 47 (41--52) \\
Reference plates & 17.0 (15.8--18.1) & 12.5 (11.7--13.4) & 10.8 (10.1--11.6) & 7.2 (6.7--7.6) & 3.9 (3.5--4.3) & 66 (60--71) \\
Overexpressed genes & 10.1 (9.3--10.8) & 6.6 (5.5--7.5) & 6.8 (5.8--8.5) & 5.0 (4.2--6.1) & 1.6 (1.1--2.3) & 59 (45--71) \\
Knocked-out genes, layout 28 & 9.3 (8.4--10.4) & 3.4 (3.1--3.8) & 1.9 (1.7--2.1) & 1.4 (1.3--1.5) & 0.1 (0.1--0.2) & 36 (32--40) \\
Knocked-out genes, 25 usual layouts & 10.8 (9.8--12.0) & 3.8 ($-$0.1 to 7.1) & 10.5 (9.4--11.6) & 9.9 (9.1--10.8) & 9.0 (8.3--9.7) & -- \\
Proteins & 8.3 (6.5--10.3) & 5.5 (4.4--6.7) & 3.4 (2.5--4.3) & 3.4 (2.8--4.0) & $-$0.3 ($-$0.5 to 0.0) & 67 (55--82) \\
L1000 & 9.6 (8.9--10.3) & 7.3 (6.6--8.0) & 7.0 (6.2--8.0) & 4.1 (2.9--5.3) & 1.0 (0.3--1.8) & 73 \\
LINCS, before whitening & 27.9 (25.8--30.1) & 21.4 (19.6--23.4) & 21.2 (19.2--23.2) & 4.8 (3.5--6.0) & $-$12.6 ($-$14.0 to $-$11.2) & 84 (82--86) \\
LINCS, whitened & 0.7 (0.6--0.8) & 0.2 (0.2--0.2) & 0.2 (0.2--0.3) & $-$0.1 ($-$0.1 to 0.0) & $-$0.2 ($-$0.2 to $-$0.1) & 41 (36--47) \\
\bottomrule
\end{tabular}

\end{table}

\textbf{Cell counts.} The public files hold no cell count for these screens, so we used the mean running number of the nuclei in the images of a well, which grows with the number of cells. The position explains 42\% of the variance of its logarithm among control wells of the overexpressed genes that hold one construct on one layout, and 17\% among those of the knocked-out genes. The authors already removed the cell count from the features by regression. Accordingly, the count explains only 5 and 1\% of the variance of the features, and after we regressed all features on the count and its square, the published test still calls 35.6 instead of 35.9\% of the overexpression placebos and 56.9 instead of 57.3\% of the constructs active. Among the knocked-out genes, the shares are 1.0 instead of 1.2\% of the placebos and 70.1 instead of 69.9\% of the genes.

\textbf{Two places.} Some genes stand in more than one position, nearly always on different layouts. Of 74 such constructs, the published test calls 70\% (61--78) active if it compares only replicates that share a position, but 41\% (30--51) if it compares only replicates that do not. For 301 knocked-out genes on the usual layouts the shares are 67\% (63--71) and 49\% (43--54).
On the reference plates, 19 compounds stand in two positions; most of them act strongly, and 96\% are called active within a position and 86\% across.

\FloatBarrier
\section{Placebos Away from the Edge Are Still Called Active}
\label{app:edge}
\Cref{tab:edge} splits treatments and placebos into the two outer rings of wells and the wells inside.
Treatments with replicates in more than one position are left out.
The published test calls more placebos active in the outer rings than inside, but inside it still calls 29\% of the overexpression placebos and 40\% of the placebos on the reference plates active.
The control wells of the overexpressed genes stand in all 24 columns and all 16 rows, so we can follow the fall towards the centre: 59, 41, 34, and 26\% of the placebos and 78, 58, 53, and 50\% of the constructs are called active in the outermost ring, the second ring, the next two rings, and further inside.

In some conditions, few placebos inside are called active: 8\% for the compounds in U2OS cells at 48 hours, 4\% for the guides in these cells at 144 hours, and 6\% among the proteins.

In the sets with one layout, 39 to 44\% of the treatments but only 25\% of the placebos stand in the two outer rings, so the minimum share for all wells may be too high there.
We therefore also calculated it within the rings: the last column of \cref{tab:edge} is the mean of $(c-f)/(1-f)$ over the treatments, where $c$ and $f$ come from the outer rings for treatments that stand there and from the inside for the others.
In the pilot the minimum share falls from 56 to 47\% (34--55), on the reference plates from 52 to 41\% (30--48), and for the overexpressed genes it stays at 33\%.

In \cref{tab:edge}, a placebo inside is still ranked among control wells of the edge. These wells differ from it, so it can look active for this reason alone.
We therefore repeated the whole test without the wells of the two outer rings.
At the cut-off of the publication, it then calls 22\% (18--26) of the placebos of the overexpressed genes active, 21\% (16--26) in the pilot, and 38\% (21--59) on the reference plates.
With the cut-off set anew for the remaining treatments, the shares are 15\% (12--18), 19\% (14--23), and 37\% (20--57), against 36, 33, and 49\% with all wells.
Not all of this fall comes from the edge, because without the outer rings a plate also has fewer control wells to rank, on average 10 instead of 15 in the screen of overexpressed genes. For comparison we therefore left out as many control positions of the whole plate, drawn at random ten times. With the cut-off set anew, 29\% (25--33) of all placebos of the overexpressed genes are then called active, 35\% (30--40) in the pilot, and 47\% (30--65) on the reference plates. Compared with these shares, the edge accounts for about half of the false calls among the overexpressed genes and in the pilot and for about a fifth on the reference plates; at the cut-off of the publication, for 30, 39, and 19\%.
The minimum share of the remaining treatments is 29, 53, and 50\%.

Among knocked-out genes, 91 to 100\% of the control wells stand in columns 2 and 23 in the 25 usual layouts, so this comparison is not possible.

\begin{table}[!ht]
\caption{Share called active by the published test in the two outer rings of wells and inside, in \% with 95\% intervals. The last two columns give the minimum share of \cref{eq:remaining}, for all wells together and by ring. In a single condition of the pilot and among the proteins, only 15 or 16 placebos stand in the outer rings, so their values by ring are uncertain; a dash means that all outer placebos are called active, and a value below zero that more placebos than treatments are, so the minimum share says nothing there. The wells of the outer rings stay in the ranking. For L1000, ``called active'' is the first condition of a gold signature (\cref{app:data}). Treatments in more than one position are left out, so the minimum shares for all wells differ from \cref{tab:analyses} by up to 2.1 points.}
\label{tab:edge}
\centering
\footnotesize
\setlength{\tabcolsep}{4pt}
\begin{tabular}{@{}lrrrrrr@{}}
\toprule
 & \multicolumn{2}{c}{treatments called active} & \multicolumn{2}{c}{placebos called active} & \multicolumn{2}{c}{minimum share} \\
\cmidrule(lr){2-3}\cmidrule(lr){4-5}\cmidrule(l){6-7}
 & outer rings & inside & outer rings & inside & all wells & by ring \\
\midrule
Pilot, all eight conditions & 78 (75--81) & 65 (61--68) & 65 (55--76) & 22 (18--27) & 56 (50--61) & 47 (34--55) \\
Pilot, compounds, A549, 24 h & 76 (68--83) & 74 (67--81) & 88 (69--100) & 13 (4--22) & 63 (53--72) & $-$2 ($-$139 to 53) \\
Pilot, compounds, A549, 48 h & 95 (90--98) & 96 (92--99) & 100 (79--100) & 58 (45--72) & 85 (72--93) & -- \\
Pilot, compounds, U2OS, 24 h & 84 (78--90) & 70 (62--77) & 75 (53--94) & 25 (13--38) & 62 (49--71) & 50 ($-$25 to 66) \\
Pilot, compounds, U2OS, 48 h & 69 (61--77) & 61 (54--68) & 50 (25--75) & 8 (2--17) & 56 (47--64) & 49 (18--61) \\
Pilot, guides, A549, 96 h & 81 (73--88) & 61 (53--68) & 33 (9--60) & 16 (6--27) & 61 (52--68) & 61 (50--68) \\
Pilot, guides, A549, 144 h & 71 (63--79) & 66 (59--73) & 33 (10--59) & 13 (4--24) & 61 (52--68) & 60 (46--68) \\
Pilot, guides, U2OS, 96 h & 85 (78--91) & 57 (49--64) & 87 (67--100) & 38 (24--52) & 35 (9--52) & 13 ($-$69 to 45) \\
Pilot, guides, U2OS, 144 h & 63 (53--71) & 38 (31--45) & 53 (27--79) & 4 (0--12) & 37 (26--46) & 29 ($-$11 to 43) \\
Reference plates & 83 (71--93) & 70 (64--77) & 76 (59--91) & 40 (21--62) & 52 (43--58) & 41 (30--48) \\
Overexpressed genes & 68 (65--72) & 51 (47--55) & 50 (43--58) & 29 (25--35) & 33 (29--38) & 33 (28--38) \\
Proteins & 47 (38--56) & 31 (24--38) & 31 (9--56) & 6 (0--14) & 29 (19--37) & 25 (4--36) \\
L1000 & 53 (50--56) & 43 (40--46) & 41 (38--44) & 29 (26--32) & 19 (16--22) & 20 (17--23) \\
\bottomrule
\end{tabular}

\end{table}

\FloatBarrier
\section{Three Other Tests Call Placebos Active as Well}
\label{app:tests}
\textbf{Energy test.} The score is the mean similarity within a group minus the mean similarity between the group and the control wells, a variant of the energy statistic \citep{szekely2013energy} that leaves out the similarity among the control wells.
\textbf{Classifier test.} A ridge classifier learns to tell the group from the control wells on all plates but one and ranks the wells of the plate left out. The score is the mean share of control wells that it ranks below the well of the group.
Both tests exchange the labels between the group and the control wells within plates, 999 times.

\textbf{Percent replicating.} This measure uses a threshold instead of a $p$-value: a group is called active if the median similarity of its replicates exceeds the 95th percentile of reference groups. \citet{way2022morphology} take the reference groups from the same position of other layouts. Here the reference groups are treated wells with shuffled names (20 times), which ignores the position, and the same threshold applies to treatments, placebos, and regrouped wells.
The authors of the JUMP pilot have made such a comparison for control wells: in a public notebook on one condition (compounds, U2OS, 48 hours), 42, 27, and 31\% of the 64 control positions exceed the 95th percentile of random groups of control wells, for three sets of features \citep{jump2024notebooks}. Their publication does not report it.

\Cref{tab:tests} gives the share of groups with $p\le0.05$ or above the threshold. We tested all placebos and up to 1,000 random treatments of each set.
Among knocked-out genes, control wells resemble each other more than treated wells do, so percent replicating passes 68\% of the placebos but also 60\% of the regrouped wells. With the 95th percentile of the regrouped wells as the threshold, it passes 14\% of these placebos, and 78\% of the overexpression placebos.

\begin{table}[!ht]
\caption{Share of groups with $p\le0.05$ (or above the threshold) under three other tests, in \% with 95\% intervals.}
\label{tab:tests}
\centering
\scriptsize
\setlength{\tabcolsep}{2.2pt}
\begin{tabular}{@{}lrrr@{\hspace{14pt}}rrr@{\hspace{14pt}}rrr@{}}
\toprule
 & \multicolumn{3}{c}{energy test} & \multicolumn{3}{c}{classifier test} & \multicolumn{3}{c}{percent replicating} \\
\cmidrule(r){2-4}\cmidrule(lr){5-7}\cmidrule(l){8-10}
 & treated & placebos & regrouped & treated & placebos & regrouped & treated & placebos & regrouped \\
\midrule
Overexpressed genes & 87 (84--89) & 80 (75--84) & 1.4 (0.6--2.2) & 84 (80--87) & 77 (72--83) & 2 (1--3) & 84 (81--87) & 82 (78--87) & 8 (6--10) \\
Knocked-out genes & 82 (79--86) & 15 (13--18) & 5 (3--6) & 94 (93--96) & 15 (12--19) & 5 (3--6) & 69 (64--73) & 68 (63--74) & 60 (55--66) \\
Reference plates & 92 (87--97) & 77 (62--91) & 5 (3--8) & 96 (92--99) & 81 (67--94) & 4 (2--6) & 85 (80--89) & 62 (48--74) & 8 (2--17) \\
Pilot, compounds, A549, 24 h & 95 (92--97) & 70 (59--81) & 3 (0--8) & 93 (90--96) & 63 (50--75) & 3 (0--8) & 89 (86--92) & 53 (41--66) & 1.6 (0.0--4.7) \\
Pilot, compounds, A549, 48 h & 99 (97--100) & 88 (78--95) & 3 (0--8) & 100 (99--100) & 89 (81--95) & 0.0 (0.0--5.6) & 96 (94--98) & 80 (69--89) & 3 (0--8) \\
Pilot, compounds, U2OS, 24 h & 92 (88--94) & 63 (50--73) & 3 (0--8) & 90 (86--93) & 59 (47--72) & 5 (0--11) & 81 (76--85) & 33 (22--45) & 0.0 (0.0--5.6) \\
Pilot, compounds, U2OS, 48 h & 89 (86--92) & 58 (45--70) & 9 (3--17) & 88 (84--92) & 47 (34--59) & 5 (0--11) & 77 (72--82) & 33 (22--45) & 0.0 (0.0--5.6) \\
Pilot, guides, A549, 96 h & 90 (86--93) & 52 (38--63) & 5 (0--12) & 93 (90--96) & 67 (55--78) & 5 (0--10) & 46 (41--51) & 8 (2--17) & 0.0 (0.0--6.0) \\
Pilot, guides, A549, 144 h & 82 (78--87) & 50 (37--62) & 3 (0--8) & 93 (90--96) & 75 (63--85) & 1.7 (0.0--5.0) & 43 (38--49) & 8 (2--17) & 0.0 (0.0--6.0) \\
Pilot, guides, U2OS, 96 h & 89 (86--92) & 77 (65--87) & 3 (0--8) & 90 (87--93) & 82 (72--90) & 7 (2--13) & 73 (68--78) & 50 (38--62) & 0.0 (0.0--6.0) \\
Pilot, guides, U2OS, 144 h & 87 (83--90) & 53 (40--65) & 0.0 (0.0--6.0) & 90 (86--93) & 63 (52--75) & 5 (0--12) & 63 (58--69) & 28 (17--40) & 0.0 (0.0--6.0) \\
\bottomrule
\end{tabular}

\end{table}

\FloatBarrier
\section{Corrections for the Position Leave False Calls in Most Screens}
\label{app:corrections}
We applied two usual corrections on top of the published profiles, for each plate and feature and on all wells, treated ones included: row and column medians in three rounds, the core of the B-score \citep{malo2006statistical}, and a local mean of the other wells within a distance of two, with weights that fall with the distance (\cref{tab:corrections}). After each correction we set the cut-off anew.
We had fixed in advance that a correction works if at most 5\% of the placebos are called active and the active constructs are confirmed at least as often as before.
In \cref{tab:corrections}, only the row and column medians for the proteins meet the first condition, and only with the published test (new version: 6\%); the second condition cannot be tested there.
Among overexpressed genes both corrections lower the false calls without removing them, and a second construct confirms more of the remaining calls.
Among knocked-out genes, the published test calls 20 and 12\% instead of 1\% of the placebos active after them, but mainly because the plates of a layout differ in their number of control wells. With equally many (\cref{app:data}), it calls none active before the corrections and 4\% (2--6) and 4\% (3--6) after them, so both then meet the first condition with this test.
The new version, which these numbers do not affect, calls 21\% of these placebos active before, 23\% after the medians, and 35\% after the local mean.

\begin{table}[!ht]
\caption{The published test and the new version of copairs after a correction for the position, in \% with 95\% intervals. A construct is ``confirmed'' if a second construct for the same gene is among the 5\% most similar constructs of its layout (\cref{app:neighbours}). The last two columns give, for the published test and the 3,254 constructs that have a second construct, the share of the active constructs that are confirmed and the share of the confirmed constructs that are active; 3,223 of these constructs have five replicate wells, as in \cref{sec:repair}.}
\label{tab:corrections}
\centering
\footnotesize
\setlength{\tabcolsep}{3.6pt}
\begin{tabular}{@{}llrrrrrr@{}}
\toprule
 & & \multicolumn{2}{c}{published test} & \multicolumn{2}{c}{new version} & of the active & of the confirmed \\
\cmidrule(lr){3-4}\cmidrule(lr){5-6}\cmidrule(lr){7-7}\cmidrule(l){8-8}
 & correction & treatments & placebos & treatments & placebos & confirmed & active \\
\midrule
Overexpressed genes & none & 57 (54--61) & 36 (31--41) & 87 (85--89) & 79 (75--84) & 35 (30--39) & 81 (77--85) \\
 & row and column medians & 33 (29--38) & 11 (8--15) & 63 (59--67) & 48 (43--54) & 49 (44--53) & 65 (58--72) \\
 & local mean & 39 (34--44) & 20 (15--26) & 66 (62--70) & 55 (50--61) & 43 (39--46) & 70 (63--76) \\
\addlinespace
Knocked-out genes & none & 70 (67--73) & 1.2 (0.3--2.2) & 97 (97--98) & 21 (17--25) & -- & -- \\
 & row and column medians & 69 (66--72) & 20 (16--24) & 72 (70--74) & 23 (19--26) & -- & -- \\
 & local mean & 73 (70--76) & 12 (9--15) & 91 (90--92) & 35 (32--39) & -- & -- \\
\addlinespace
Reference plates & none & 76 (69--84) & 49 (31--68) & 92 (87--97) & 81 (69--93) & -- & -- \\
 & row and column medians & 74 (65--82) & 36 (21--54) & 88 (81--95) & 69 (53--84) & -- & -- \\
 & local mean & 73 (66--82) & 35 (24--51) & 88 (82--95) & 68 (53--82) & -- & -- \\
\addlinespace
Proteins & none & 39 (33--45) & 13 (5--20) & 55 (50--61) & 34 (23--45) & -- & -- \\
 & row and column medians & 23 (19--28) & 0.0 (0.0--5.6) & 33 (27--38) & 6 (2--13) & -- & -- \\
 & local mean & 33 (28--38) & 11 (5--19) & 43 (37--48) & 22 (13--33) & -- & -- \\
\bottomrule
\end{tabular}

\end{table}

\textbf{Position means.} The published processing of the gene screens subtracts from every well the mean of its position over all plates. To see what this step does, we scaled the unprocessed profiles by plate (median and median absolute deviation, values cut at $\pm50$) and tested them at $p\le0.05$ with and without it. We left out 30 of 721 and 14 of 598 features because more than half of the wells of some plate share one value, which the scaling cannot handle.
The step helps. Among overexpressed genes it lowers the share of placebos from 55\% (50--60) to 23\% (19--27), of mixtures from 48 to 6\%, and of constructs from 66 to 38\%. Among knocked-out genes, here again with different numbers of control wells, it lowers the share of mixtures from 71 to 15\%, of shuffled names from 48 to 14\%, of placebos from 16 to 3\%, and of genes from 80 to 72\%. Position medians give the same shares to within 2 points.
The means remove what all layouts share at a position. What is particular to one batch or layout stays, and it still makes 23\% of the overexpression placebos pass.

\FloatBarrier
\section{False Calls Grow with the Number of Replicate Plates in Four Sets}
\label{app:replicates}
We drew the stated number of replicate plates from each layout, repeated the test, and averaged over 20 such draws, of which the new version tested two (\cref{tab:replicates}). Treatments with exactly one well per plate enter, at most 1,000 in each draw.
All numbers of plates use the same layouts and laboratories, so the reference plates come from the three laboratories with at least 16 of them.
We also left out control positions that some plates lack, so that every well is ranked among equally many control wells; otherwise the random scores of the old version change with the number of plates.
In every set the share of placebos with $p\le0.05$ is largest with the most plates, although the old version calls fewer placebos active with four reference plates than with two or three, because it becomes stricter: its share of regrouped wells falls from 2--4\% to below 1\%.

\begin{table}[!ht]
\caption{Share of groups with $p\le0.05$ against the number of replicate plates, in \% with 95\% intervals. ``Old'' and ``new'' are the two versions of copairs; for the pilot, ``old'' is its earlier form (\cref{app:data}).}
\label{tab:replicates}
\centering
\footnotesize
\setlength{\tabcolsep}{3.2pt}
\begin{tabular}{@{}lrrrrrrr@{}}
\toprule
 & & \multicolumn{2}{c}{treatments} & \multicolumn{2}{c}{placebos} & \multicolumn{2}{c}{regrouped wells} \\
\cmidrule(lr){3-4}\cmidrule(lr){5-6}\cmidrule(l){7-8}
 & plates & old & new & old & new & old & new \\
\midrule
Reference plates & 2 & 51 (49--54) & 55 (52--58) & 15 (13--16) & 16 (12--20) & 4 (3--5) & 3 (2--4) \\
 & 3 & 56 (53--58) & 60 (57--63) & 17 (15--20) & 27 (22--32) & 2 (1--3) & 4 (4--5) \\
 & 4 & 54 (51--57) & 69 (67--72) & 11 (9--14) & 34 (29--39) & 0.3 (0.2--0.4) & 3 (2--5) \\
 & 6 & 63 (60--65) & 82 (80--84) & 19 (16--23) & 54 (48--60) & 0.2 (0.2--0.3) & 4 (3--6) \\
 & 8 & 68 (65--71) & 86 (83--88) & 26 (21--30) & 64 (58--70) & 0.0 (0.0--1.9) & 4 (3--5) \\
 & 12 & 74 (71--77) & 91 (89--93) & 36 (30--41) & 83 (78--87) & 0.0 (0.0--1.9) & 4 (2--5) \\
 & 16 & 77 (74--79) & 94 (92--95) & 41 (35--47) & 90 (86--93) & 0.0 (0.0--1.9) & 3 (1--6) \\
\addlinespace
Overexpressed genes & 2 & 32 (29--35) & 35 (32--39) & 16 (13--18) & 18 (15--20) & 2 (2--2) & 2 (2--3) \\
 & 3 & 43 (40--46) & 59 (55--62) & 22 (19--24) & 42 (37--47) & 0.8 (0.6--1.0) & 3 (2--4) \\
 & 4 & 51 (47--55) & 75 (72--77) & 29 (25--33) & 60 (55--65) & 0.2 (0.1--0.3) & 3 (2--4) \\
 & 5 & 54 (51--58) & 82 (79--85) & 32 (27--37) & 73 (68--77) & 0.0 (0.0--0.1) & 2 (2--3) \\
\addlinespace
Pilot, compounds & 2 & 69 (67--71) & 72 (70--75) & 35 (31--39) & 36 (31--42) & 4 (4--5) & 4 (3--6) \\
 & 3 & 75 (73--78) & 83 (81--85) & 38 (33--43) & 52 (46--58) & 1.2 (0.8--1.5) & 3 (2--5) \\
 & 4 & 80 (77--82) & 90 (89--92) & 45 (38--51) & 64 (58--70) & 0.6 (0.4--0.9) & 6 (4--7) \\
\addlinespace
Pilot, guides & 2 & 51 (49--53) & 53 (51--56) & 26 (23--29) & 26 (22--31) & 4 (3--4) & 5 (2--8) \\
 & 3 & 59 (57--61) & 71 (68--73) & 27 (23--32) & 41 (36--46) & 1.3 (1.0--1.7) & 5 (3--8) \\
 & 4 & 71 (68--73) & 85 (83--87) & 35 (29--41) & 61 (55--67) & 0.5 (0.4--0.6) & 4 (3--5) \\
\bottomrule
\end{tabular}

\end{table}

\FloatBarrier
\section{Second Constructs Confirm 56\% of the Calls That Stay and 20\% of Those That Drop Out}
\label{app:neighbours}
\textbf{Calibrated test.} For the overexpressed genes we rank the mAP of each construct among the mAP values of the 657 placebos, and for the knocked-out genes among those of 63,571 mixtures from ten random draws. A mixture holds five wells in one position from five layouts, on plates with five different replicate numbers, which nearly always belong to five batches. We score every construct among all control wells of its plates, as in the published test, and every placebo among the other control wells of its plates, so that no placebo stands in its own ranking. A placebo thus meets one control well fewer per plate than a construct, which makes the test slightly stricter: if every construct also loses one control position, drawn at random, 21 instead of 20\% stay active. The Benjamini--Hochberg level is 10\%, as in the publication. It gives a cut-off of $p_{\mathrm{cal}}\le0.020$ for the constructs, so at most 12 of the 657 placebos may score as high as an active construct (whose mAP is then at least 0.884), and of 0.056 for the knocked-out genes.

The mAP depends on the number of wells, so we compare only treatments and reference groups with five wells. For the knocked-out genes we use only the plates of the 25 usual layouts, without the plate that is named like layout 2; 6,422 genes have five wells there, and the other 1,549 have no result. The published test orders the treatments by their $p$-value and not by their mAP, but this matters little: with the published $p$-value as the score in \cref{eq:calibrated}, 21 instead of 20\% of the constructs stay active, and 97\% of the constructs get the same answer.

The result depends on the reference. With the placebos of a single control construct, 14 to 23\% of the overexpressed constructs stay active, with the placebos inside the outermost ring 24\%, with those inside the two outer rings 26\%, and if every construct is compared with placebos of its own rings 20\%.
With mixtures 82\% would be active, because mixtures combine wells from several batches and so miss the position effects of each batch (\cref{sec:audit}).
Among knocked-out genes, 95\% would be active with placebos as the reference, because all treated wells differ from the control wells.
Mixtures as the reference are too lenient here as well: of the groups of control wells of layout 28, 22\% pass this test, 30\% of those without a guide and 14\% of those with a non-targeting guide.
With the wells of layout 28 as the reference, only 21\% (0--27) of the knocked-out genes stay active, 40\% (34--47) if we use only its wells with a non-targeting guide, and none (0--21) with its wells without a guide.
One such layout thus cannot settle which knocked-out genes have an effect.

The main text calibrates only the two gene screens. One condition of the pilot has 60 or 64 placebos, so $p_{\mathrm{cal}}$ cannot fall below $1/61$ or $1/65$, and the number of active treatments jumps with single placebos: the calibrated test would call 40, 0, 41, and 37\% of the compounds and 0, 36, 0, and 0\% of the guides active in the four conditions of each kind. On the reference plates, one laboratory has as few placebos (64 to 68). L1000 has enough (14,391 vehicle signatures in 281 positions). If we compare the 75th percentile of the replicate correlations with these, 12\% (9--15) instead of 47\% of the compound signatures stay active at a false discovery rate of 10\%, because the value must then be at least 0.50 and not 0.2.

\textbf{Independent evidence.} \Cref{tab:genes} compares constructs that both tests, only the published test, or neither test calls active. For the published test we take the authors' own list of calls here. We measure the similarity of two constructs by the cosine of the means of their wells, each scaled to length 1. The second construct of a gene stands in another position of another layout; 3,223 of the 13,658 constructs with five replicate wells have one. It confirms the first if it is among the 5\% of its own layout that are most similar to the first. If a gene has several other constructs, the table averages over them, and we count a construct as confirmed if at least half of them confirm it, which holds for the 792 constructs of \cref{sec:repair}. The 3,223 constructs represent all 13,658: 21, 36, and 43\% of them stay active, drop out, or are called active by neither test, against 20, 36, and 43\% of all. The calibrated test keeps the constructs with the highest scores, so some difference between those that stay and those that drop out is expected. The comparison with chance (5\%) and with the constructs that neither test calls active (10\%) shows how little support the calls that drop out have (20\%).
Nearby positions do not explain the agreement: the constructs next to the second construct are on average more similar to the first one than 49 to 51\% of their layout, where chance gives 50\%.

\textbf{An estimate from second constructs.} Second constructs also show how many constructs have an effect. Suppose that all constructs that stay active have an effect, that any other construct with an effect is confirmed as often as these (56\%), and that a construct without an effect is confirmed by chance (5\%). Of those that drop out, 20\% are confirmed, so $(20-5)/(56-5)=29\%$ (24--33) of them have an effect, and of those that neither test calls active 10\% (7--13). Together with all that stay active, 35\% (30--40) of the constructs have an effect. (The intervals in this paragraph and the next set the cut-off of the calibrated test anew in every resample.) If one in ten of those that stay active had no effect, the estimate would be 32\%. Weak effects are probably confirmed less often than strong ones, and then the true share is higher: 40\% if the other effects are confirmed in 43\% of the cases, and 50\% if only in 31\%. The estimate is compatible with the minimum share of 33\% in \cref{tab:analyses}, which is a lower limit. The two are not fully independent, because the placebos also decide which constructs stay active.

The same estimate gives the number of false calls. The published test calls 7,763 of the 13,658 constructs active. Under the same assumptions, $100-29=71\%$ of the 4,981 calls that drop out have no effect, which is 46\% (39--51) of all published calls. If the other effects are confirmed in 43 or 31\% of the cases, it is 39\% (34--45) or 27\% (21--34). This agrees with the ``up to 42\% (35--49)'' of \cref{sec:audit} within the intervals.
Chance confirms some constructs as well: 5\% of those without an effect that have one other construct, and 10\% of those that have two, because one of the two is enough. These are about 113 of the 792. Without them, the published test calls 88 and the calibrated test 59\% of the confirmed constructs active, instead of 81 and 50\%.

\textbf{Genes that the cells do not express.} Expression values in U2OS cells come from the annotation files of the publication; a gene counts as not expressed below 0.1 on the scale $\log_2(\mathrm{TPM}+1)$ and as expressed from 1. The published test calls 62\% of the 978 knocked-out genes that are not expressed and 74\% of the expressed ones active, and the calibrated test 43 and 61\%. With layout 28 as the reference the shares are 12 and 25\%, and with its non-targeting guides 28 and 45\%. Cutting the DNA can disturb a cell even if the gene is silent, so not all of these calls need to be false.

\begin{figure}[!ht]
\centering
\includegraphics{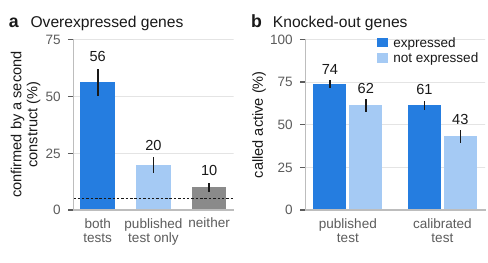}
\caption{\textbf{Genes that only the published test calls active find little support in independent evidence.}
(a)~Share of overexpressed constructs whose second construct for the same gene, in another position of another layout, is among the 5\% most similar constructs of its layout (dashed: chance), for constructs that both tests, only the published test, or neither test calls active.
(b)~Share of knocked-out genes called active, for genes that the cells express and genes that they do not express. Bars show 95\% intervals.}
\label{fig:genes}
\end{figure}

\begin{table}[!ht]
\caption{Independent evidence for genes called active by both tests, by the published test only, and by neither test, in \% with 95\% intervals. By chance, 5\% of the partners are among the 5\% most similar, and 50\% of a layout is less similar than the partner. The protein complexes come from CORUM \citep{giurgiu2019corum}, in the annotation file of the publication.}
\label{tab:genes}
\centering
\footnotesize
\setlength{\tabcolsep}{4pt}
\begin{tabular}{@{}llrrr@{}}
\toprule
 &  & both tests & published test only & neither test \\
\midrule
Overexpression, second construct of the gene & among the 5\% most similar & 56 (50--62) & 20 (17--23) & 10 (8--12) \\
 & share of the layout that is less similar & 80 (77--83) & 63 (61--65) & 57 (56--59) \\
Overexpression, gene in the same complex & among the 5\% most similar & 16 (14--18) & 9 (8--10) & 6 (5--7) \\
 & share of the layout that is less similar & 57 (56--59) & 54 (53--55) & 52 (51--52) \\
Knockout, gene in the same complex & among the 5\% most similar & 16 (15--18) & 6 (4--8) & 6 (5--8) \\
 & share of the layout that is less similar & 57 (56--59) & 50 (46--53) & 51 (49--53) \\
\bottomrule
\end{tabular}

\end{table}

\textbf{Most similar genes.} The position also influences which genes look alike. For every gene we took the ten most similar genes on other layouts and the ten most similar genes on the same layout, by the cosine of the mean profiles and without pairs of the same gene. We counted how many of them stand in the position of the gene or within 1.5 wells of it, and compare this with the share among all genes that could be chosen (``expected''). Among overexpressed genes, 7.7\% (7.0--8.4) of the similar genes on other layouts stand in the same position (expected 0.27\%) and 18.4\% within 1.5 wells (expected 2.3\%). On the same layout, 14.3\% stand within 1.5 wells (expected 2.0\%). Among knocked-out genes the shares are 3.1\% (2.9--3.4) in the same position (expected 0.31\%), 7.6\% within 1.5 wells on other layouts (expected 2.6\%), and 8.7\% on the same layout (expected 2.4\%), where library plates may group related genes.

\FloatBarrier
\section{The Repaired Score Keeps Most Differences between Image Models}
\label{app:ranking}
\textbf{Models and processing.} JUMP-lite compares features from CellProfiler \citep{stirling2021cellprofiler}, DINOv2 \citep{oquab2024dinov2}, OpenPhenom \citep{kraus2024camae}, SubCell \citep{gupta2024subcell}, MorphEM \citep{agrawal2026chammi}, and an untrained DINOv2 in eleven tasks \citep{munoz2026jumplite}. Four of these tasks use the score of \cref{eq:map}. We take the released features and follow the public code of the authors: the median over all images of a well, a scaling of each plate, principal components, and an alignment of the batches, in which every batch is whitened on its control wells and then given the covariance of the control wells of all batches. A constant $\epsilon$ is added to the diagonal of both covariances. The features of CellProfiler are first filtered and turned into normal scores. \Cref{tab:settings} lists the settings. The authors chose theirs on validation treatments by two measures, the score of \cref{eq:map} (activity) and the agreement of compounds with one target (consistency). For the two networks that we added, the Cell Painting CNN and EfficientNet, we took the setting of the authors' grid with the best activity on the same treatments, which favours these two networks in a comparison by activity. The scores depend on the settings, so the ranking compares models together with their settings.

Our scores of the five networks on the authors' held-out treatments agree with the 20 scores in their repository to within 0.007, and those of CellProfiler to within 0.041. The order of the two best models depends on the processing: on the knocked-out genes, MorphEM leads CellProfiler in the repository (0.75 against 0.66) and in our run, whereas the article, which scores other versions of the features, has CellProfiler ahead (0.82 against 0.78).

\begin{table}[!ht]
\caption{Settings of the image models in \cref{fig:models}b,~c and \cref{tab:ranking}. The authors of JUMP-lite chose theirs on validation treatments by activity and consistency; for the two networks that we added we used the same treatments and activity alone.}
\label{tab:settings}
\centering
\footnotesize
\setlength{\tabcolsep}{6pt}
\begin{tabular}{@{}lllrrl@{}}
\toprule
model & scaling of each plate by & taken from & $\epsilon$ & components & chosen by \\
\midrule
Cell Painting CNN & mean and standard deviation & all wells & 0.2 & 128 & we \\
CellProfiler & median and median absolute deviation & all wells & 0.1 & 196 & authors \\
EfficientNet & mean and standard deviation & control wells & 0.2 & 128 & we \\
MorphEM & mean and standard deviation & control wells & 1 & 304 & authors \\
OpenPhenom & mean and standard deviation & all wells & 0.2 & 150 & authors \\
SubCell & mean and standard deviation & control wells & 0.2 & 96 & authors \\
DINOv2 & mean and standard deviation & control wells & 0.1 & 304 & authors \\
DINOv2, untrained & mean and standard deviation & all wells & 0.05 & 304 & authors \\
\bottomrule
\end{tabular}

\end{table}

\textbf{Groups.} We use layouts with exactly one plate in each of five batches, 17 with compounds and 25 with knocked-out genes. The other two tasks that use the score of \cref{eq:map}, the overexpressed genes and a second set of compounds, have no such layouts. A mixture takes one position and one plate of another layout from every batch. ``Shuffled names'' are here the same wells in groups that share no treatment, position, or layout (in \cref{tab:groups} they share the layout). The scores of the treatments in \cref{tab:ranking} are means over the 1,761 compounds and 5,021 knocked-out genes for which every model has a benchmark score and a repaired score. The share that mixtures earn compares them with the treatments in the same wells.

\textbf{Repaired score.} For every ordered pair of replicates A and B, this score counts how many wells resemble A less than B does, among the wells in the same position on the neighbouring layouts of the batch of B. Neighbouring layouts form blocks of about six that were handled one after the other in every batch.
Let $x_1,\dots,x_n$ be the wells of treatment $t$ in the $n$ batches, $O_j$ the other treated wells (for placebos, the other control wells) in their position on the neighbouring layouts of batch $j$, and $s(x,y)=\langle x,y\rangle/\sqrt{\|x\|\,\|y\|}$ the similarity (\cref{app:proofs} says why we do not use the cosine). The repaired score is
\begin{equation}
R(t)=\frac{2}{n(n-1)}\sum_{i\ne j}\frac{\#\{x\in O_j:s(x_i,x)<s(x_i,x_j)\}}{|O_j|}-1,
\label{eq:repaired}
\end{equation}
where ties count one half. A treatment may lack one of its five replicates, and at least three layouts of a block must fill the position.
Suppose that no treatment in a position has an effect, that the position has the same effect in all layouts, and that the layouts of every batch stand in a new random order. Then $x_j$ and the wells in $O_j$ are exchangeable (\cref{prop:valid}b), so each term of the sum is one half on average, and $R(t)$ is zero on average. In JUMP-lite the order was not random but nearly the same in every batch, and placebos keep a small repaired score of 0.01 to 0.08.

\textbf{Scaling on the control wells.} The settings of the Cell Painting CNN, CellProfiler, OpenPhenom, and the untrained DINOv2 scale each plate on all its wells, so the treatments of a layout shift its plates in every batch. For the repaired score and the exact test we therefore scaled the plates of these models on their control wells. With the scaling of the benchmark score, placebos would keep 0.27 among compounds and 0.17 among knocked-out genes for the Cell Painting CNN, 0.12 and 0.08 for OpenPhenom, and 0.02 and 0.11 for CellProfiler.

\textbf{Comparisons.} A difference between two models counts as clear if the 95\% interval from resampling layouts and treatments excludes zero. Among compounds, the repaired score leaves open the leads of OpenPhenom over SubCell and of CellProfiler over MorphEM. Among knocked-out genes it reverses the leads of EfficientNet over the Cell Painting CNN and of SubCell over OpenPhenom, and it leaves open those of EfficientNet over MorphEM and CellProfiler, of MorphEM over CellProfiler, and of SubCell over DINOv2. Among the models that JUMP-lite itself compares, MorphEM thus leads the benchmark score of the knocked-out genes and shares the lead with CellProfiler in the repaired score (0.50 and 0.49).
If we first subtract from every model the repaired score of its placebos, the result for the knocked-out genes stays the same, but among compounds only 11 of the 19 differences remain clear: the 402 placebos that all models share keep more in some models than in others (0.00 to 0.09), so leads shrink, and their small number widens the intervals. The exact test of \cref{prop:valid}b, with the cut-off that 5\% of the placebos reach, separates the models less: 5 of the 20 differences among knocked-out genes are clear, none of the 19 among compounds, and none is reversed.

\begin{table}[!ht]
\caption{Scores of the image models in JUMP-lite. For the benchmark score and the calls we follow the processing of its authors; for the repaired score every plate is scaled on its control wells. Scores: 0 = chance, 1 = perfect retrieval. ``Share'': score of the mixtures in \% of the score of the treatments in the same wells. ``Called active'': by the published test of the benchmark, at a false discovery rate of 5\%; the mixtures of compounds and nearly all groups of knocked-out genes meet different numbers of control wells, which makes this test less strict (\cref{app:data}), so these shares are, if anything, too high. A dash: not calculated, because the scores are near chance.}
\label{tab:ranking}
\centering
\footnotesize
\setlength{\tabcolsep}{2.2pt}
\begin{tabular}{@{}llrrrrrrrrr@{}}
\toprule
 & & \multicolumn{5}{c}{benchmark score} & \multicolumn{2}{c}{repaired score} & \multicolumn{2}{c}{called active (\%)} \\
\cmidrule(lr){3-7}\cmidrule(lr){8-9}\cmidrule(l){10-11}
 & model & treatments & mixtures & share (\%) & shuffled & placebos & treatments & placebos & treatments & mixtures \\
\midrule
Compounds & Cell Painting CNN & 0.40 & 0.12 & 29 & 0.03 & 0.06 & 0.33 & 0.08 & 43 & 19 \\
 & CellProfiler & 0.32 & 0.12 & 35 & 0.03 & 0.09 & 0.27 & 0.02 & 52 & 27 \\
 & EfficientNet & 0.32 & 0.11 & 33 & 0.03 & 0.15 & 0.27 & 0.07 & 27 & 14 \\
 & MorphEM & 0.31 & 0.12 & 38 & 0.03 & 0.19 & 0.25 & 0.05 & 23 & 15 \\
 & OpenPhenom & 0.27 & 0.09 & 33 & 0.02 & 0.08 & 0.19 & 0.04 & 18 & 7 \\
 & SubCell & 0.25 & 0.11 & 45 & 0.03 & 0.15 & 0.17 & 0.02 & 15 & 11 \\
 & DINOv2 & 0.17 & 0.05 & 31 & 0.01 & 0.21 & 0.14 & 0.01 & 11 & 1 \\
 & DINOv2, untrained & 0.03 & 0.02 & -- & 0.01 & 0.05 & 0.01 & $-$0.01 & -- & -- \\
 & Random numbers & 0.02 & 0.01 & -- & 0.01 & 0.05 & 0.00 & 0.00 & -- & -- \\
\addlinespace
Knocked-out genes & EfficientNet & 0.89 & 0.70 & 79 & 0.62 & 0.25 & 0.48 & 0.05 & 99 & 99 \\
 & Cell Painting CNN & 0.84 & 0.31 & 37 & 0.10 & 0.06 & 0.63 & 0.07 & 98 & 59 \\
 & MorphEM & 0.78 & 0.48 & 62 & 0.39 & 0.27 & 0.50 & 0.03 & 96 & 89 \\
 & CellProfiler & 0.73 & 0.27 & 36 & 0.09 & 0.11 & 0.49 & 0.06 & 93 & 54 \\
 & SubCell & 0.52 & 0.31 & 60 & 0.22 & 0.20 & 0.25 & 0.04 & 78 & 59 \\
 & OpenPhenom & 0.48 & 0.21 & 44 & 0.09 & 0.06 & 0.30 & 0.03 & 75 & 30 \\
 & DINOv2 & 0.46 & 0.26 & 56 & 0.19 & 0.28 & 0.27 & 0.02 & 68 & 45 \\
 & DINOv2, untrained & 0.03 & 0.03 & -- & 0.03 & 0.03 & 0.01 & 0.00 & -- & -- \\
 & Random numbers & 0.01 & 0.01 & -- & 0.01 & 0.05 & 0.00 & 0.02 & -- & -- \\
\bottomrule
\end{tabular}

\end{table}

\FloatBarrier
\section{Networks Recognise Single Wells in the Cell Classification Task}
\label{app:cells}
\textbf{The task.} Nine papers compare networks on this task: ContextViT \citep{bao2023contextvit}, ChannelViT \citep{bao2024channelvit}, and seven that followed \citep{pham2024dichavit,delorenci2025scaling,lian2025icvit,pham2025chamaevit,yun2025moevit,kim2026mucavit,zhang2026chansformer}. The best accuracies that they report are 57.7\% for ContextViT (on the best of its three plates), 74.8\% for ChannelViT, and, in the order above, 69.2, 62.2, 85.7, 92.2, 70.2, 95.1, and 84.1\% for the seven, all with eight channels except the 62.2\%, a fine-tuned network with the five fluorescence channels (without fine-tuning: 45.2\% with five and 51.6\% with all eight).
ContextViT used three plates of the JUMP pilot with one classifier per plate; the other papers use one of them, BR00116991 (compounds, A549 cells, 24 hours). The authors of ContextViT and ChannelViT released it as 229,228 crops of single cells with eight channels, in which all pixels outside the cell are zero. The plate holds 160 target genes with two wells each, 64 control wells that share one label and stand in 22 of the 24 columns, and nothing else. In 14 targets the two wells hold the same compound, and in 146 two compounds for the same target (in four of these, the same compound under two sample numbers). We checked in the public loader that the label is a function of the well and that the published split draws cells at random (60\% training, 20\% validation, 20\% test).

\textbf{Made-up classes.} We divided the 64 control wells at random into 32 classes of two wells and trained one network on 192 classes. Three seeds draw the pairs, the initial weights, and the order of the cells anew.
\textbf{Data.} Up to 300 cells per well, 109,814 cells in total, averaged over $4\times4$ pixels to $56\times56$, square root of the intensities.
\textbf{Network.} A residual network with widths 64, 128, and 256, random flips and quarter turns, AdamW, a one-cycle learning rate, 12 epochs. All settings were fixed before the first run.
\textbf{Nine numbers.} The mean intensity of the eight channels inside the cell and the size of the cell, with a classifier of two hidden layers.

\textbf{Training and other well.} We train on the training cells of one well of every class and test on the test cells of both wells. \Cref{tab:cells} gives the results of every seed.

\textbf{Published network.} We took the released weights of ChannelViT-S/8 for all eight channels \citep{bao2024channelvit}.
Its training used the training cells of every well and gave the 64 control wells one label.
We computed its features for up to 20 validation cells and 10 test cells of every control well and of both wells of 32 random targets, and fitted a linear discriminant with a shrunken covariance to the validation cells.
On average over the wells, it names the right one of 64 control wells for 63.1\% (56.2--69.2) of the test cells and the right one of 64 treated wells for 87.3\% (83.3--90.8), and on average over the targets the right one of 32 targets for 90.7\% (88.0--93.3).
The nine numbers alone, in the same kind of classifier, find the right control well for 31.1\% (25.2--36.9), so up to half of this accuracy needs no network. This is the best of three penalties on the covariance; with the penalty that we used for the network they reach 15.0\%.
Of the 236 cells that the features of the network assign to a wrong control well, 32.2\% (23.9--40.3) go to a well at most three wells away, where chance is 7.2\%.
Of the cells that they assign to a well of the right target, 98.2\% (95.7--99.8) go to the right one of its two wells; for the 5 targets with the same compound in both wells the share is 97.9\% (93.7--100.0).

\begin{table}[!ht]
\caption{Share of test cells assigned to the right class (mean over classes) in the single-cell task, in \% with 95\% intervals from resampling classes. Chance is 0.5\%. The last two columns split the targets by whether their two wells hold one compound or two.}
\label{tab:cells}
\centering
\footnotesize
\setlength{\tabcolsep}{3.4pt}
\begin{tabular}{@{}lllrrrrr@{}}
\toprule
classifier & trained on & tested on & seed & targets & made-up classes & one compound & two compounds \\
\midrule
image network & published split & same wells & 0 & 42.4 (39.0--45.7) & 24.9 (19.3--30.8) & 58.8 (45.1--71.8) & 40.8 (37.6--44.1) \\
 & published split & same wells & 1 & 41.3 (37.9--44.6) & 26.9 (22.8--31.6) & 56.8 (44.2--69.5) & 39.8 (36.6--43.2) \\
 & published split & same wells & 2 & 41.1 (37.9--44.4) & 25.8 (19.9--31.7) & 58.5 (46.1--70.6) & 39.5 (36.3--42.9) \\
 & one well per class & training well & 0 & 46.4 (42.7--50.1) & 33.1 (25.9--40.4) & 55.1 (39.8--69.4) & 45.6 (41.7--49.7) \\
 & one well per class & training well & 1 & 45.7 (42.1--49.5) & 30.0 (23.6--36.6) & 52.3 (38.9--64.9) & 45.1 (41.0--49.2) \\
 & one well per class & training well & 2 & 46.3 (42.4--50.4) & 34.8 (26.5--43.2) & 51.0 (33.4--68.6) & 45.8 (41.9--49.9) \\
 & one well per class & other well & 0 & 1.9 (0.9--3.1) & 0.1 (0.0--0.2) & 6.2 (0.9--13.7) & 1.5 (0.6--2.7) \\
 & one well per class & other well & 1 & 1.9 (0.7--3.3) & 0.8 (0.0--2.3) & 10.7 (0.8--24.6) & 1.0 (0.4--1.7) \\
 & one well per class & other well & 2 & 2.2 (1.0--3.7) & 0.5 (0.1--1.0) & 10.7 (1.0--24.5) & 1.4 (0.6--2.5) \\
\addlinespace
nine numbers & published split & same wells & 0 & 23.6 (21.3--26.0) & 14.1 (10.4--18.4) & 31.9 (21.1--44.1) & 22.8 (20.6--25.2) \\
 & published split & same wells & 1 & 23.1 (20.8--25.3) & 16.0 (13.1--19.6) & 31.8 (22.1--42.5) & 22.2 (20.1--24.5) \\
 & published split & same wells & 2 & 23.4 (21.3--25.9) & 16.5 (12.1--21.5) & 31.8 (21.6--42.6) & 22.6 (20.5--25.0) \\
 & one well per class & training well & 0 & 30.6 (27.4--33.5) & 25.4 (20.1--30.9) & 35.0 (22.8--47.2) & 30.1 (27.1--33.2) \\
 & one well per class & training well & 1 & 33.2 (30.2--36.4) & 23.8 (18.8--28.6) & 34.0 (22.1--45.8) & 33.2 (29.9--36.7) \\
 & one well per class & training well & 2 & 31.7 (28.7--35.4) & 24.9 (18.5--32.2) & 35.7 (20.8--51.4) & 31.4 (28.2--34.7) \\
 & one well per class & other well & 0 & 1.2 (0.6--1.8) & 0.2 (0.0--0.4) & 2.4 (0.4--4.8) & 1.1 (0.6--1.7) \\
 & one well per class & other well & 1 & 1.3 (0.7--2.1) & 0.4 (0.0--0.9) & 5.8 (0.6--11.9) & 0.9 (0.4--1.4) \\
 & one well per class & other well & 2 & 1.2 (0.6--1.8) & 1.0 (0.1--2.4) & 3.5 (0.4--8.7) & 0.9 (0.5--1.5) \\
\bottomrule
\end{tabular}

\end{table}

\FloatBarrier
\section{With Four or Five Simulated Plates, Six Layouts per Batch Find as Many Effects as 24}
\label{app:design}
\textbf{Simulated effects on measured wells.} For \cref{fig:power} we added effects to measured profiles on the computer. The placebos of the overexpressed genes receive the measured mean difference of a real construct, that is, the mean difference between its wells and the control wells of their plates, multiplied by the strength. The 792 donors are the constructs that a second construct confirms (\cref{app:neighbours}). Every placebo receives five random donors, one after the other. ``Different positions'' are the same wells in groups in which every replicate stands in another position. A group with an added effect is ranked among the other control wells of its plates, and the calibrated test compares its score with those of the 657 placebos without an added effect. At strength 0 the calibrated test therefore calls 1.8\% active by design. The cut-offs are those of the screen: $p\le0.057$ for the old version, 0.087 for the new version, and 0.020 for the calibrated test.

The simulation compares the tests with each other, but it does not predict how many effects a test finds in a screen. The added difference is itself measured, so it contains noise and whatever the position of the donor added, and it comes on top of the position effect of the placebo. All wells of the group share this noise, so it acts like an effect: if other placebos serve as donors, which have no effect, the calibrated test still calls 16\% (13--20) of the groups active at half strength and 87\% (84--90) at full strength. At strength 1 it therefore finds 97\% of the groups with confirmed constructs as donors, but it calls only 50\% of these donors themselves active.

The tests also have different cut-offs. The new version finds half of the groups in different positions at strength 0.31, but at the cut-off of 0.087 that it has in the screen with a fixed layout. For a comparison at equal error, we set a cut-off on the mAP in each design, so that the same share of the groups without an effect passes. At 2\%, the error of the calibrated test, half of the groups are found at a strength of 0.50 in one position and of 0.36 in different positions; at 5\%, at 0.41 and 0.32. The fixed layout thus costs 0.14 or 0.09 of the strength. We interpolated these strengths between the simulated ones.

\begin{table}[!ht]
\caption{Share of groups called active, in \% with 95\% intervals from resampling layouts. These are the numbers of \cref{fig:power}.}
\label{tab:power}
\centering
\footnotesize
\setlength{\tabcolsep}{3pt}
\begin{tabular}{@{}lrrrrrr@{}}
\toprule
strength (1: as measured, noise included) & 0 & 0.25 & 0.5 & 0.75 & 1 & 1.5 \\
\midrule
one position, old version (published) & 36 (31--41) & 66 (61--71) & 94 (92--95) & 100 (99--100) & 100 (100--100) & 100 (99--100) \\
one position, calibrated test & 1.8 (1.0--2.7) & 11 (9--13) & 50 (47--54) & 86 (83--89) & 97 (95--98) & 100 (100--100) \\
different positions, old version & 0.2 (0.0--0.5) & 11 (9--12) & 61 (59--64) & 95 (94--96) & 100 (100--100) & 100 (99--100) \\
different positions, new version & 4.7 (3.2--6.4) & 37 (34--39) & 90 (89--92) & 100 (99--100) & 100 (99--100) & 100 (99--100) \\
\bottomrule
\end{tabular}

\end{table}

\textbf{Simulated screens.} Here all values are simulated. We drew wells from \cref{eq:model} with normally distributed terms for 60 positions and 100 features: a position effect whose standard deviation is 0.6 times the noise of one well, and an effect in 20\% of the treatments. For every setting we simulated ten screens of 48 layouts, handled in batches of 3 to 24 layouts, and applied the exact test of \cref{prop:valid}b to every treatment, with all combinations of layouts if there are at most 1,000 and otherwise with 1,000 random ones. At a moderate effect, whose standard deviation is 0.45 times the noise of one well, six layouts per batch find 58, 75, and 83\% of the active treatments ($p\le0.05$) with 3, 4, and 5 replicate plates, and 24 layouts find 61, 74, and 83\%. Three layouts find 47, 72, and 82\%. Treatments without an effect have $p\le0.05$ in 2.4 to 5.5\% of the cases.

A screen has to limit the false discovery rate, and then the smallest possible $p$-value counts, which is $1/K^n$ with $K$ layouts and $n$ plates. At this effect and a false discovery rate of 10\%, six and 24 layouts find 54 and 54\% of the active treatments with four plates and 70 and 70\% with five. With three plates they find 21 and 33\%, because the smallest value for six layouts, $1/6^3=1/216$, is about as large as the cut-off that this rate demands. Three layouts find none with three or four plates and 65\% with five.

These results hold because a position has the same effect in all simulated layouts. If every layout adds a position effect of its own, with a standard deviation of 0.1, 0.2, or 0.3 times the noise, treatments without an effect have $p\le0.05$ in 6, 12, and 27\% of the cases with six layouts and four replicate plates. Such an effect can come from a stock plate that fills one layout only, and a random order of the layouts cannot remove it. New positions on every plate can, for example with copies of the compound library that are arranged differently. On simulated plates, layouts that spread treatments and controls evenly over the plate did better than random ones \citep{rodriguez2023plaid}.

\textbf{Plate order.} In JUMP-lite the layouts were handled in nearly the same order in every batch, and control wells of plates that are close in this order resemble each other more. We therefore permuted layouts only within blocks of about six neighbours. The placebos still have $p\le0.05$ in 6 to 13\% of the cases for the seven models, against 12 to 88\% of the same placebos with the published test. The share falls in 13 of these 14 cases; for the Cell Painting CNN among compounds it is 13 against 12\%.

For the overexpressed genes we compared 567 of the 657 placebos, those whose position was measured on all plates of at least three layouts of their batch, with the wells in this position on the other two or three layouts, whatever these wells hold, with the similarity of \cref{app:proofs}. All plates of a layout belong to one batch in this screen (one layout is spread over two), so we exchanged the layouts between plates with the same rank in the order of their names. Of these placebos, 11\% (9--14) have $p\le0.05$, against 31\% (24--38) with the published test, and of the 12,160 constructs that this comparison can test, 29\% (26--31). At a false discovery rate of 10\%, it calls 25\% (22--27) of these constructs active, more than the calibrated test (20\%), but it also protects less: at the same cut-off ($p\le0.025$), 7\% (5--9) of the placebos pass.

\FloatBarrier
\section{Six of 35 Recent Papers Name the Position, and Two Leave Out Pairs That Share One}
\label{app:literature}
On 23 December 2026 we searched the titles, abstracts, and comments of arXiv papers first submitted since January 2024 for the names of the JUMP data sets and for general terms such as ``Cell Painting'' and ``morphological profiling''. Of the 58 papers that we found, 27 meet our rule: they compare representations, models, or processing on one of the audited data sets by retrieval, matching, clustering, or classification of treatments. On 25 December we searched for the names of the gene expression data (L1000, Connectivity Map, LINCS), which gave three more papers, and we found five more while reading. We left out one paper that its authors had withdrawn. We searched the text of every paper for the position and the layout and read every hit.

\Cref{tab:literature} lists the 35 papers. MOTIVE \citep{arevalo2024motive}, RxRx3-core \citep{kraus2025rxrx3core}, a study of untrained networks \citep{svatko2026bioimaging}, MorphoHELM \citep{hayir2026morphohelm}, CP-BG-Bench \citep{treis2026pairedview}, and BRUSH \citep{musial2026brush} name the position or the layout as a confounder; MorphoHELM and BRUSH also leave out pairs of wells that share a position. MOTIVE subtracts the mean of every position.

\begin{table}[!ht]
\caption{Papers that compare models, representations, or processing on an audited data set. ``Names it'': the text explicitly names the well position or the plate layout as a confounder. ``Leaves out'': the evaluation leaves out pairs of wells that share a position; ``no'' includes papers that compare no pairs of wells.}
\label{tab:literature}
\centering
\scriptsize
\setlength{\tabcolsep}{3pt}
\begin{tabular}{@{}l>{\raggedright\arraybackslash}p{3.2cm}>{\raggedright\arraybackslash}p{3.9cm}>{\raggedright\arraybackslash}p{4.2cm}cc@{}}
\toprule
arXiv & paper & data & evaluation & names it & leaves out \\
\midrule
2404.10242 & CA-MAE & JUMP pilot (CPJUMP1) & replicate and sibling retrieval & no & no \\
2404.18960 & Leak Proof CMap & L1000 & replicate compactness, mechanism retrieval & no & no \\
2405.16419 & DiChaViT & one plate of the JUMP pilot, single cells & cell classification, 161 classes & no & no \\
2406.08649 & MOTIVE & JUMP main set (cpg0016) & compound-gene link prediction & yes & no \\
2411.02572 & ViTally Consistent & JUMP main set (cpg0016) & retrieval of known gene relationships & no & no \\
2503.09826 & IC-ViT & one plate of the JUMP pilot, single cells & cell classification, 161 classes & no & no \\
2503.19149 & Campfire & JUMP main set (cpg0016), reference plates & compound classification & no & no \\
2503.19331 & ChA-MAEViT & one plate of the JUMP pilot, single cells & cell classification, 161 classes & no & no \\
2503.20158 & RxRx3-core & JUMP main set (cpg0016) & retrieval of known gene relationships & yes & no \\
2504.09544 & MICON & JUMP main set (cpg0016) & replicate matching across batches & no & no \\
2505.18745 & C3R & JUMP pilot (CPJUMP1) & replicate retrieval, nearest neighbours & no & no \\
2506.06290 & CellCLIP & JUMP pilot (CPJUMP1) & replicate detection, sister matching & no & no \\
2509.06986 & CellPainTR & JUMP main set (cpg0016) & replicate retrieval against controls & no & no \\
2510.19887 & SD-VAE for Cell Painting & JUMP pilot (CPJUMP1) & phenotypic activity & no & no \\
2511.17400 & MoE-ViT & one plate of the JUMP pilot, single cells & cell classification, 161 classes & no & no \\
2512.20833 & CHAMMI-75 & JUMP pilot (CPJUMP1) & phenotypic activity and consistency & no & no \\
2601.22331 & BALANS & JUMP main set (cpg0016) & clustering of treatments after batch correction & no & no \\
2603.13377 & Untrained baselines & JUMP main set (cpg0016), positive controls & replicate retrieval & yes & no \\
2604.20824 & CS-ARM-BN & JUMP main set (cpg0016), positive controls & mechanism classification & no & no \\
2604.22832 & TIDE & JUMP pilot (CPJUMP1) & one-shot classification of perturbations & no & no \\
2605.15383 & MorphoHELM & JUMP main set (cpg0016), reference plates & replicate and mechanism retrieval & yes & yes \\
2606.03435 & CP-Agent & JUMP pilot (CPJUMP1) & compound classification and matching & no & no \\
2608.07632 & JUMP-lite & JUMP main set (cpg0016) & phenotypic activity and consistency & no & no \\
2609.12761 & CP-BG-Bench & JUMP main set (cpg0016) & replicate retrieval & yes & no \\
2609.21280 & MIRCID & L1000 & mechanism retrieval & no & no \\
2609.30433 & MoCoP v2 & JUMP main set (cpg0016) & molecule-image retrieval & no & no \\
2609.36406 & PhenoAIR & JUMP main set (cpg0016) & mechanism classification & no & no \\
2610.07997 & Activity without readouts & JUMP main set (cpg0016) & activity classification & no & no \\
2610.30104 & BatchBench & JUMP main set (cpg0016) & compound classification, unseen laboratories & no & no \\
2611.06015 & ChanSFormer & one plate of the JUMP pilot, single cells & cell classification, 161 classes & no & no \\
2611.10497 & MuCa-ViT & one plate of the JUMP pilot, single cells & cell classification, 161 classes & no & no \\
2611.18849 & DINO BoC & one plate of the JUMP pilot, single cells & cell classification, 161 classes & no & no \\
2611.29055 & Inverse perturbation modeling & L1000 & classification of the knocked-out gene & no & no \\
2612.23259 & BRUSH & JUMP reference plates & replicate retrieval & yes & yes \\
2612.38195 & CREST & L1000 & retrieval of treatments & no & no \\
\bottomrule
\end{tabular}

\end{table}

\FloatBarrier
\section{The New Version Calls Placebos Active in Three Older Screens}
\label{app:further}
The sets in \cref{tab:further} are not part of the audit, because we did not repeat a published analysis of them.
We ran both versions of copairs at $p\le0.05$.
Two preprints of \cref{tab:literature} applied copairs to similar data: ``Activity without readouts'' (arXiv 2610.07997) calls 91\% of 10,680 compounds active in the whole screen of which BBBC036 is a part, and CP-BG-Bench \citep{treis2026pairedview} scores RxRx1 and names the test, but reports no share of active siRNAs.

\begin{table}[!ht]
\caption{Share of groups with $p\le0.05$ in further data sets, in \% with 95\% intervals. For RxRx1, ``treatments'' are siRNAs, ``placebos'' are groups of different siRNAs in one position (mixtures), and ``regrouped'' are groups of different siRNAs in different positions. In BBBC037, regrouped wells have no interval if some are called active, because the repeats use the same wells of one layout.}
\label{tab:further}
\centering
\footnotesize
\setlength{\tabcolsep}{3.6pt}
\begin{tabular}{@{}llrrrrrr@{}}
\toprule
 & & \multicolumn{3}{c}{old version} & \multicolumn{3}{c}{new version} \\
\cmidrule(lr){3-5}\cmidrule(l){6-8}
 & features & treatments & placebos & regrouped & treatments & placebos & regrouped \\
\midrule
BBBC022 & Cell Painting CNN, as released & 11 (10--13) & 0.0 (0.0--1.1) & 0.0 (0.0--1.1) & 46 (39--50) & 18 (15--22) & 6 (5--7) \\
 & Cell Painting CNN, scaled & 52 (45--57) & 25 (22--29) & 0.3 (0.0--0.9) & 81 (78--83) & 63 (60--66) & 5 (4--7) \\
 & Cell Painting CNN, whitened & 38 (34--43) & 0.3 (0.0--0.9) & 0.0 (0.0--1.1) & 81 (79--83) & 31 (27--35) & 6 (5--7) \\
\addlinespace
BBBC036 & Cell Painting CNN, as released & 8 (7--10) & 0.2 (0.0--0.7) & 0.0 (0.0--0.8) & 46 (40--52) & 21 (17--24) & 5 (4--6) \\
 & Cell Painting CNN, scaled & 27 (20--32) & 3 (2--4) & 0.0 (0.0--0.8) & 69 (64--74) & 49 (39--60) & 5 (3--7) \\
 & Cell Painting CNN, whitened & 33 (27--37) & 0.7 (0.2--1.1) & 0.0 (0.0--0.8) & 81 (77--84) & 43 (38--48) & 5 (3--7) \\
 & CellProfiler, scaled & 26 (21--30) & 4 (3--6) & 0.0 (0.0--0.8) & 65 (61--69) & 49 (44--54) & 7 (5--8) \\
\addlinespace
BBBC037 & Cell Painting CNN, as released & 29 (24--34) & 6 (0--14) & 0.0 (0.0--10.0) & 61 (56--66) & 49 (31--66) & 4 \\
 & Cell Painting CNN, scaled & 59 (54--64) & 31 (17--46) & 0.0 (0.0--10.0) & 83 (79--87) & 69 (54--83) & 3 \\
 & Cell Painting CNN, whitened & 99 (98--100) & 9 (0--20) & 0.0 (0.0--10.0) & 100 (99--100) & 40 (23--57) & 1.4 \\
 & CellProfiler, scaled & 62 (57--66) & 40 (26--57) & 0.0 (0.0--10.0) & 80 (75--84) & 66 (49--80) & 4 \\
\addlinespace
RxRx1 & embeddings of the release & 100 (100--100) & 5 (4--6) & 4 (4--5) & 100 (100--100) & 4 (4--5) & 4 (3--5) \\
\bottomrule
\end{tabular}

\end{table}

\textbf{Three older sets} keep their layouts fixed: BBBC022 holds 1,600 compounds on 20 plates of five layouts \citep{gustafsdottir2013multiplex}, BBBC036 about 2,200 compounds on 55 plates of seven layouts \citep{bray2017dataset}, and BBBC037 overexpressed genes on five plates of one layout \citep{rohban2017systematic}.
They give 1,539, 2,238, and 349 treated and 320, 449, and 35 control positions.
We took the features that \citet{moshkov2024learning} released for them in three forms: as released, scaled on every plate by the median and the median absolute deviation of its control wells, and whitened by their authors. For BBBC036 and BBBC037 we added the published CellProfiler features in the scaled form.
With the new version, 18 to 69\% of the placebos and 1 to 7\% of the regrouped wells have $p\le0.05$; with the old version the shares are 0 to 40\% and at most 0.3\%. The share of placebos depends on the processing. It is highest after the scaling in all three sets, and in BBBC022 and BBBC036 it is lowest for the features as released.
The released whitening was fitted on all control wells, placebos included.
In BBBC037, \citet{rohban2017systematic} saw no surplus of small $p$-values in their own check. They used another test, corrected for row and column medians, and left out the wells at the edge; we corrected nothing and kept all wells, so we cannot tell which of these differences matters.

\textbf{RxRx1} \citep{sypetkowski2023rxrx1} gives its siRNAs random positions: its 51 experiments use 49 random arrangements of 1,108 siRNAs.
We grouped the experiments of a cell type by four, which gives 11 sets; the three experiments that share one arrangement fall into different sets.
We tested a random half of the siRNAs, and to save time we formed the mixtures from two of the four plates of every experiment.
Most plates have only one untreated well, so we ranked each well against all other treated wells of its plate, and we used mixtures instead of placebos: four wells with four different siRNAs in one position. For comparison we also grouped four wells with four different siRNAs in four positions.
With the new version, 100\% of the siRNAs have $p\le0.05$, 4.3\% (3.6--5.0) of the mixtures, and 4.0\% (3.4--4.5) of the groups from different positions.
These features thus show no sign of a position effect, so RxRx1 cannot tell whether random positions protect a test. The release does not say how the features were made; a network that was trained to recognise these siRNAs in changing positions may have learned to ignore the position.

\end{document}